\documentclass[nonacm,screen]{jair}
\setcopyright{none}
\authorsaddresses{Contact: \href{mailto:dbalduzzi@gmail.com}{dbalduzzi@gmail.com}.}
\AtBeginDocument{%
  \fancypagestyle{standardpagestyle}{\fancyhf{}%
    \fancyfoot[C]{\footnotesize\thepage}}%
  \fancypagestyle{firstpagestyle}{\fancyhf{}%
    \fancyfoot[C]{\footnotesize\thepage}}%
  \pagestyle{standardpagestyle}}
\RequirePackage[datamodel=acmdatamodel,style=acmauthoryear,backend=biber,giveninits=true,uniquename=init,useprefix=true]{biblatex}

\xpatchbibmacro{date+extradate}{\setunit*{.\space}}{\setunit*{\addperiod\space}}{}{}
\usepackage{longtable}
\usepackage{mathtools}
\usepackage{bm}
\usepackage{tabularx,array}
\usepackage{adjustbox}
\usepackage{placeins}
\usepackage{enumitem}
\setlist{itemsep=2pt,topsep=3pt}
\setlist[itemize]{labelsep=0.6em}
\usepackage{algorithm}
\usepackage{algpseudocode}
\algtext*{EndIf}\algtext*{EndFor}\algtext*{EndFunction}

\theoremstyle{acmplain}
\newtheorem{proposition}{Proposition}
\newtheorem{lemma}{Lemma}
\theoremstyle{acmdefinition}
\newtheorem{definition}{Definition}

\usepackage[framemethod=default]{mdframed}
\mdfdefinestyle{shaded}{hidealllines=true,backgroundcolor=black!4,innerleftmargin=8pt,innerrightmargin=8pt,
  innertopmargin=5pt,innerbottommargin=5pt,leftmargin=0pt,rightmargin=0pt,skipabove=6pt,skipbelow=6pt}
\surroundwithmdframed[style=shaded]{definition}
\surroundwithmdframed[style=shaded]{proposition}
\surroundwithmdframed[style=shaded]{lemma}
\surroundwithmdframed[style=shaded]{example}
\surroundwithmdframed[style=shaded]{remark}
\usepackage{needspace}
\makeatletter
\let\korigparagraph\paragraph
\renewcommand\paragraph{\def\@toclevel{4}%
  \@startsection{paragraph}{4}{\parindent}%
  {-.25\baselineskip \@plus -1\p@ \@minus -.2\p@}%
  {-3.5\p@}%
  {\ACM@NRadjust{\@parfont\@adddotafter}}}
\makeatother

\newenvironment{widefigure}[1][tbp]{\begin{figure}[#1]}{\end{figure}}
\newenvironment{widetable}[1][tbp]{\begin{table}[#1]}{\end{table}}

\newcommand{\bJ}{\mathbf J}
\newcommand{\bI}{\mathbf I}

\newcommand{\bN}{\mathbf N}
\newcommand{\bP}{\mathbf P}

\DeclareMathOperator{\im}{im}
\newcommand{\ign}{\bm{\Delta}}
\newcommand{\knw}{\kappa}
\newcounter{expt}
\newcommand{\experiment}[2]{\refstepcounter{expt}\label{#1}\paragraph{Experiment~\theexpt: #2.}}
\newcommand{\codeavailability}{\textbf{Code:} \url{https://github.com/dbalduzzi/tracking}}
\newcommand{\papertitle}{Weighing the World: How Physical Systems\\Can Hold Knowledge and Know}
\newcommand{\paperabstract}{%
What is it for a physical system to know about the world? We propose that knowledge is tracking, and knowing is intrinsic knowledge. A system holds knowledge of the world to the extent that predictions taken from its state track, that is, move as its input does when the world is perturbed. Its \emph{intrinsic predictions} are reference points fixed by its responses, the inputs it weighs each new item against; the system \emph{knows} a cause insofar as one of them tracks it. In gradient descent the intrinsic prediction is the network's output, the one target for which the parameter update is zero. At inference, attention heads and gated recurrent units have intrinsic predictions built in, their centres. Training decides which centres track: a head's centre comes to track a cause when the head weighs several items of evidence about it. At the phase change where induction heads arise, a head comes to attend to a token's earlier continuations and its centre to track the continuation. Knowledge composes along causal paths: knowledge that runs through the path a cause takes is an explanation, and knowing that does is understanding. Transformers that answer two-hop questions through the intermediate statement hold an explanation; given a shortcut, they hold the same knowledge without one; when the statements repeat, the heads that hop weigh the copies, and the networks understand the chain. Trained gains are close to optimal, and when a pretrained language model answers from a document, answers that contradict it are marked by how little the document counts. Knowledge, knowing, explanation and understanding thus become derivatives measured from a system's responses.}
\begin{document}

\title[Weighing the World]{\papertitle}
\author{David Balduzzi}
\email{dbalduzzi@gmail.com}
\renewcommand{\shortauthors}{Balduzzi}

\begin{abstract}
\paperabstract

\smallskip\noindent\codeavailability
\end{abstract}

\maketitle

\section{Introduction}
\label{sec:intro}

What is it for a physical system to know about the world? Books and databases contain knowledge, in some sense, yet plainly do not know: they go out of date without noticing, and cannot be surprised. People know. For a language model it is harder to say. Asking questions and judging the answers \citep{turing1950} is not enough: about a static world, a system that knows and one that stores answers can say the same things, and differ only in how they respond when the world changes. Judging a system's history is not enough either: the data and objective it was trained on are not present when it runs.

This paper takes a third approach: knowing is a measurable property of a system's coupling to the world. Two systems with different histories, one designed and one trained, can weigh the same measurements in the same way and so know the same quantity (\S\ref{ssec:calib}); and a system whose world has changed stops knowing, though it and its past have not (\S\ref{sec:knowing}). The crux is counterfactual: whether the system's prediction would change if the world were otherwise, and how the system weighs its input against that prediction. History explains how a system comes to know, but not what its knowing is.

The framework covers empirical knowledge, expressed as derivatives at the present state; deductive knowledge, where there is no cause to perturb, is out of scope. Stored facts are records, like a book or a language model's parameters; a language model has knowledge of the world through what it reads in its context (\S\ref{par:lm}).

Two familiar examples illustrate what the paper means by knowing. A learner trained by gradient descent ends with outputs that move with its targets: had whatever produces the targets been different, its outputs would differ in the same way. It gets there by being corrected, each target compared with what it would have said, and the learner changed in proportion to the difference, by less as it settles (\S\ref{sec:learning}). An induction head does the same within a single context \citep{elhage2021framework,olsson2022induction}. A model that has read ``Mr Okonkwo'' several times continues ``Mr'' with ``Okonkwo'', and would have continued with another name had the context said one: at ``Mr'' its induction heads weigh the earlier continuations, and their centres move with the name (\S\ref{ssec:induction}).

Both systems' responses move with something in the world; both meet each new item with something to compare it against and a degree to which it counts. The paper defines these as \emph{tracking}, the \emph{intrinsic prediction} and the \emph{weight} (\S\ref{sec:methods}). The intrinsic prediction and the weight together are the system's \emph{frame}. A system \emph{knows} a cause insofar as its intrinsic prediction tracks it. Knowing matters for three reasons. A system weighs each new item against its intrinsic prediction, so the residual is news about the world only when that prediction tracks: a system that knows registers where the world differs, as a person can be surprised and a book cannot. Knowing does not depend on the analyst's choice of probe, since the system's responses fix the intrinsic prediction. Finally the gain, how much the input counts against the intrinsic prediction, is a confidence measured from those responses, which marks hallucination (\S\ref{ssec:calib}).

Frames are built into modern architectures: attention, like a gated recurrent cell, mixes what arrives with what is already there, so every attention head has a frame when its gain is unsaturated (\S\ref{sec:mixing}). Tracking is learned: in small transformers and over the pretraining of two Pythia models \citep{biderman2023pythia}, heads' centres come to track a token's continuation at the phase change in which induction heads form (Experiment~\ref{exp:induction}). Intrinsic predictions come with the architecture, and knowing with training.

Knowledge composes along the paths by which a cause reaches the input, which gives explanation and understanding (\S\ref{sec:compose}). The definitions are tested on the cases epistemology uses (\S\ref{app:forms}), and the experiments test the definitions, not a benchmark: each is built so that the right answer is known and the definitions predict what an analysis of attention alone does not (\S\ref{sec:results}).

\paragraph{Contributions.}
\begin{enumerate}[label=(\arabic*),leftmargin=*,labelsep=0.5em,itemsep=2pt,topsep=3pt]
  \item \textbf{Knowledge as a derivative} (\S\ref{sec:methods}). Tracking, the intrinsic prediction, knowing and the weight are defined through derivatives of the system coupled to its world: truth is zeroth-order, knowledge first-order. The definitions apply to filters and networks alike, are computed by automatic differentiation, and do not need the system's history.
  \item \textbf{Intrinsic predictions are built into modern architectures} (\S\ref{sec:mixing}). Folding a stream mixes what arrives with what is held, and when a variable sets the mix, the mix has a frame; modern architectures that fold streams have frames by construction: moving averages, gated recurrent cells and attention heads have intrinsic predictions in closed form whenever their gain is unsaturated.
  \item \textbf{Explanation and understanding} (\S\S\ref{sec:compose} and~\ref{ssec:twohop}). Ignorance obeys the chain rule, so knowledge of a cause can run through an intermediate or around it. A prediction holds an explanation to the degree that it tracks the intermediate moved alone. Transformers that answer two-hop questions about their context through the intermediate statement hold one; given a shortcut, the same architectures hold the same knowledge without one. When the statements repeat, the hop heads weigh their copies and understand the chain.
  \item \textbf{Weighing predicts knowing} (\S\S\ref{par:weigh}, \ref{sec:induction} and~\ref{ssec:twohop}). A head's centre comes to track a cause when the head weighs several items of evidence about it, its value map passes what they carry, and the cause's best estimate is an average of them. In the induction networks nearly every weighing head tracks such a cause, and in networks that read several interleaved streams, or answer two-hop questions whose statements repeat, most do; almost none that select do. A cause whose best estimate needs coefficients of both signs, such as an oscillator, is beyond the average any single head holds (\S\ref{par:convex}), though a reliability cue, a weight whose settings the network met in training, gives it a centre that tracks the oscillator in part.
  \item \textbf{Trained gains on noisy measurements are close to optimal, and document sensitivity marks hallucination} (\S\S\ref{sec:conf} and~\ref{ssec:calib}). In pretrained readers of two families, the answer's sensitivity to the document, the derivative the gain is defined from, marks the answers that contradict the document better than stated confidence and a trained attention detector, on a standard benchmark and on distractors; a bias that raises it turns answers given from memory into the document's.
\end{enumerate}

\section{Learning as a frame}
\label{sec:ideas}\label{sec:learning}

Learning by gradient descent illustrates the framework's components, knowledge, the intrinsic prediction, knowing and the weight, before \S\ref{sec:methods} defines them. The simplest example is a running average.

\paragraph{A running average has a frame.}
It is updated by
\begin{equation*}
  \bar x\gets \bar x+\frac{1}{t}(x-\bar x)
\end{equation*}
with $t$ the number of signals seen, the current one included: a centre $\bar x$, a residual $x-\bar x$, and a gain $1/t$. Changing $t$ changes the update for every signal except one equal to the present mean, which leaves the mean where it is however many signals have been seen. $t$ is a \emph{weight}, which sets the gain $1/t$, and the mean, the learner's estimate of the input's expected value, is the \emph{intrinsic prediction}; together they are its \emph{frame}. Gradient descent and Bayesian updating of a mean have this form, and softmax attention and gated cells build it in (\S\ref{sec:mixing}).

\paragraph{Gradient descent has a frame.}
Consider a learner: a network $f_W$ together with the optimiser that trains it. Its internal variables are the network's parameters $W$ and the optimiser's state; at each step it receives an example $s$ and a target $x$, and its response is the update to $W$.\footnote{A note on notation, which departs from the usual one. In machine learning $x$ usually denotes the network's input. Here the system is the learner, and the learner's input is the target, so $x$ denotes the target; the network reads the example $s$. Thus $s$ is the example, $x$ the target, $\hat x=f_W(s)$ the network's output, and $\ell(x,\hat x) = \frac{1}{2}\|x-\hat x\|^2$ the loss.} For squared error $\frac{1}{2}\|x-\hat x\|^2$, with $\hat x=f_W(s)$ the network's output on the present example and $\bJ_{\hat x\leftarrow W}=\partial\hat x/\partial W$, gradient descent with learning rate $\eta$ makes the update
\begin{equation}\label{eq:update}
  W\gets W + \eta\,\bJ_{\hat x\leftarrow W}^\intercal(x-\hat x),
\end{equation}
which has the running average's form: a centre $\hat x$, a residual $x-\hat x$, and a gain $\eta\,\bJ_{\hat x\leftarrow W}^\intercal$. The output $\hat x$ is the one target that would lead to no parameter update, whatever the rate, because the residual is zero when $x=\hat x$; it is the learner's intrinsic prediction (below).

The gain has two factors. The learning rate says how much residuals count, and is a weight when it changes with a variable of the learner: the step count, through a schedule, or the gradients' running averages, in an adaptive optimiser. The output's gradient $\bJ_{\hat x\leftarrow W}$ says which parameters to credit; the learner computes it at every step, it enters the update only through the gain, and the update at $\hat x$ is zero whatever it is, so it is a weight too, centred on the output, even at a constant rate, whenever it changes with the example or the parameters. A running average at a constant rate has gradient $1$ and no weight. The parameters change the gain as well, but they also move the output, and with it the residual, so $\hat x$ is not their centre. Appendix~\ref{app:learning} gives more details and extensions to cross-entropy and reinforcement learning.

\paragraph{The learner's two roles.}
The learner's output $\hat x$ plays two roles. As a \emph{prediction} of the targets, it holds \emph{knowledge} of a cause to the extent that it moves with the cause when the cause is perturbed (Definition~\ref{def:corr}). Since the update, Eq.~\eqref{eq:update}, weighs every target against it, it is also the learner's \emph{intrinsic prediction}: with the output's gradient as its weight, it makes up the learner's \emph{frame} (Definition~\ref{def:expected}). The learner \emph{knows} a cause to the degree that its intrinsic prediction tracks it (Definition~\ref{def:ksig}). In the learner both roles fall on one output, so knowledge and knowing coincide; in general they come apart (\S\ref{sec:knowing}). The gain is \emph{calibrated} to the extent that the intrinsic prediction's actual errors warrant it (\S\ref{sec:conf}). The loss shapes the learner's update, and so its frame, but the definitions refer only to the update: a system with no loss, such as an attention head at inference, also has a frame (\S\ref{sec:mixing}).

\paragraph{Training and inference.}
What the network knows during training becomes a record when training stops. Its output may still track through the inputs it receives, but that knowledge is now extrinsic: once training stops, no update responds to the targets, so nothing weighs them against the output. At inference, the network knows what its inputs report, such as a document's content or a token's earlier continuations, only if it weighs them against intrinsic predictions. That requires a second frame, which modern architectures build in (\S\ref{sec:mixing}).

\section{The framework}
\label{sec:methods}

The framework distinguishes three standings a system can have towards a cause. A \emph{record} is a trace left by tracking that has ended, such as a book or a trained network's parameters: coupled to nothing now, it tracks nothing. The system \textbf{holds} \emph{knowledge} of a cause when a prediction taken from its state tracks it (\S\ref{sec:corr}). The knowledge is \emph{extrinsic} when that prediction is picked out from outside the system, as by an analyst. The system \emph{knows} a cause insofar as one of its intrinsic predictions, which its own responses fix, tracks it (\S\ref{sec:knowing}): knowing is intrinsic knowledge. A record is neither.

Extrinsic knowledge belongs to the system together with a choice of readout; knowing belongs to the system. An intrinsic prediction $\hat x$ is a reference point fixed by the system's responses: the input whose effect does not depend on how much the system weighs its input. The residuals $x-\hat x$ reach the system's responses, so the system registers when the world differs from what it expects. A thermometer's reading tracks the temperature, but nothing in the thermometer registers when its reading is wrong. The gain on an intrinsic prediction has consequences: it can be calibrated or not, and it marks answers that contradict their document (\S\S\ref{sec:conf} and~\ref{ssec:calib}). A larger system can know (intrinsically) what a subsystem only holds extrinsically, by weighing its input against the readout: the network's output is the learner's intrinsic prediction while the optimiser trains it (\S\ref{sec:learning}); a database's entries are known by a system that consults and weighs them. A record, in turn, becomes knowledge again when something couples to it: a reader's prediction, moved by a book's text, tracks the causes that shaped the text (\S\ref{app:comp}).

\subsection{Knowledge: predictions that track}
\label{sec:setting}\label{sec:corr}

Variables are connected in a directed acyclic graph over time; the \emph{system} is a subset and the rest is the \emph{world}. At step $t$ the system has \emph{inputs} $x_t$, everything that arrives from the world at that step, and \emph{internal variables} $z_t$, what it has from earlier steps. It is a pair of maps,
\begin{equation}\label{eq:system}
  y_t=F(x_t,z_t),\qquad z_{t+1}=G(x_t,z_t,y_t),
\end{equation}
giving its \emph{responses} $y_t$ and what it keeps. Its \emph{actions} $a$ are the responses with edges into the world. The world has a \emph{state} $q_t$ and \emph{sources} $\xi_t$, its innovations, with dynamics $q_{t+1}=f_q(q_t,a_t,\xi_t)$ and readout $x_t=f_x(q_t)$. $\bJ_{o\leftarrow v}$ is a one-step Jacobian, $\bJ^{\rm cl}_{o\leftarrow v}$ its closed-loop counterpart over a window, and $\bJ^{{\rm cl}\setminus v}_{o\leftarrow u}$ the closed-loop Jacobian with $v$ clamped at its actual values. A \emph{cause} $u$ of the input is one of the world's sources at an earlier step, or a fixed cause such as a constant of the dynamics. 

A \emph{prediction} is a linear readout $p$ of variables the system computes, with values in the same space as its input, so the \emph{residual} $r_t:=x_t-p(z_t)$ is defined. Only linear readouts are allowed, so that the readout function cannot do the work: knowledge belongs to the state, not to the readout. The analyst chooses the prediction; most experiments use the output of a prediction head.

\begin{definition}[Ignorance; tracking; knowledge]\label{def:corr}
  For a cause $u$ of the input $x_t$, write $\partial_u$ for the closed-loop derivative with respect to $u$, the closed-loop Jacobian $\bJ^{{\rm cl}\setminus a}_{\cdot\leftarrow u}$ with the system's acts between $u$ and $t$ clamped at their actual values. For a prediction $p$, with $p_t:=p(z_t)$, the responses of the input and of the prediction to $u$ are $\partial_ux_t$ and $\partial_up_t=\bJ_{p\leftarrow z}\,\partial_uz_t$. 
  
  For responses $a$ of the input and $b$ of a prediction to the same change, with $a\neq0$, $b$ \textbf{tracks} $a$ to the degree
  \begin{equation}\label{eq:degree}
    \knw(a,b):=1-\frac{\|a-b\|^2}{\|a\|^2}\in(-\infty,1],
  \end{equation}
  fully when $\knw(a,b)=1$, with the Frobenius norm when $a$ and $b$ are matrices. The \textbf{ignorance} is the residual's response, $\ign_u:=\partial_ur_t=\partial_ux_t-\partial_up_t$, the part of the cause's effect on the input that the prediction does not follow.

  The system holds \textbf{knowledge} of the cause along a direction $e$, in the prediction $p$, to the degree
  \[
    \knw_u(e):=1-\frac{\|\ign_u\,e\|^2}{\|\partial_ux_t\,e\|^2},
  \]
  and pooled over the cause's covariance $\Sigma_u$, to the degree
  \begin{equation}\label{eq:var}
    \bar\knw_u:=1-\frac{\|\ign_u\,\Sigma_u^{1/2}\|^2}{\|\partial_ux_t\,\Sigma_u^{1/2}\|^2}.
  \end{equation}
\end{definition}

\noindent
The acts are clamped, so we measure how the prediction follows the world, not how a policy answers it.
The residual says how far the prediction is from the input; the ignorance says how far it would be from the input had the cause been different. A learner driven by its residuals reduces both: each update of Eq.~\eqref{eq:update} shrinks the ignorance, along the directions the parameters can reach, by the same factor as the residual while the output is linear in the parameters (Appendix~\ref{app:learning}).

\paragraph{Properties of $\knw$.}\label{par:kappa} $\knw$ is an $R^2$, written $\knw_u$ when the prediction and direction are clear. For $a\neq0$, let $\theta$ denote the angle between $a$ and $b$ and $r=\|b\|/\|a\|$:
\begin{enumerate}[label=(\arabic*),leftmargin=*,labelsep=0.5em,itemsep=1pt,topsep=2pt]
  \item $\knw(a,b)=\cos^2\theta-(r-\cos\theta)^2$: the direction caps tracking at $\cos^2\theta$, and a mismatch of scale costs the rest (the convex limit's $\tfrac12$ is $\cos^245^\circ$, \S\ref{par:convex});
  \item $\knw=1$ if and only if $b=a$; $\knw(a,0)=0$, a prediction that does not respond; and $\knw<0$ when $\|a-b\|>\|a\|$, as when the prediction moves against the world and \emph{misknows}, with no lower bound;
  \item $\knw$ is unchanged when $a$ and $b$ are rescaled together or rotated together, but not under other linear maps, so it depends on the input's units;
  \item the pooled $\bar\knw_u$ is the average of $\knw_u(e)$ over directions $e$ drawn with covariance $\Sigma_u$, weighted by $\|\partial_ux_t\,e\|^2$.
\end{enumerate}

\paragraph{Why a derivative?} Knowledge is counterfactual: a stopped clock and a running one can show the same time; they differ in what they would show had the time been different. The smallest counterfactual is an infinitesimal perturbation of a cause. Truth is zeroth-order and knowledge first-order (Figure~\ref{fig:square}c): the stopped clock has $r=0$ at the right minute and $\knw=0$ always, true by luck \citep{russell1948}, and a thermometer that reads two degrees high has $r\neq0$ and $\ign_u=0$, false but tracking. Tracking needs a trace: a change in the world that has just reached the input has not yet left a trace in the system, so $\partial_up_t=0$ along it, and even the optimal predictor is wholly ignorant of it; that ignorance is the news the residual carries.

\begin{widefigure}[t]
  \centering
  \includegraphics[width=0.92\textwidth]{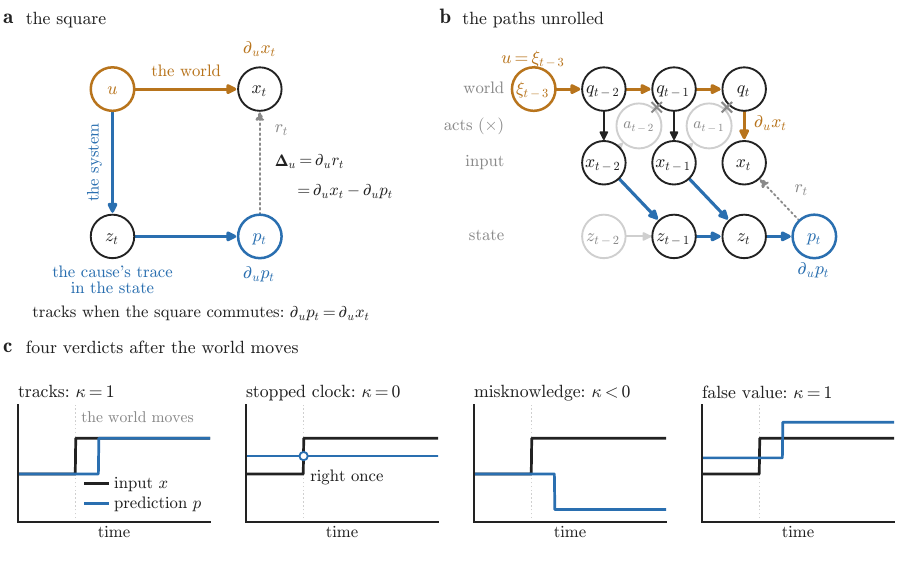}
  \Description{Three panels. A commutative square from a cause to the input through the world and to the prediction through the system; the same paths unrolled over four steps; and four small plots of a prediction against the input after the world moves.}
  \caption{\textbf{Tracking.} \textbf{(a)} The square: a cause $u$ reaches the input through the world (ochre, $\partial_ux_t$) and the prediction $p_t=p(z_t)$ through the system (blue, $\partial_up_t$); the residual $r_t$ (dotted) compares them, and the ignorance $\ign_u$ is its response. \textbf{(b)} The paths unrolled, from a source $u=\xi_{t-3}$ through earlier inputs and the state, with the acts clamped (crosses). \textbf{(c)} Four verdicts for a prediction $p$ after the world moves: moving with it, $\knw=1$; staying put, the stopped clock, right only as the input passes it, $\knw=0$; moving against it, $\knw<0$; moving with it at an offset, $\knw=1$ with a false value.}
  \label{fig:square}
\end{widefigure}

\subsection{The frame: weight and intrinsic prediction}
\label{sec:frame}

Consider a balance. With equal masses in the pans, the beam stays level however sensitive the balance; with unequal masses it tips, the more so the more sensitive the balance. Equal masses are the one input whose outcome does not depend on the sensitivity. The running average of \S\ref{sec:learning} has such a reference point: a signal equal to the present mean leaves the update the same, however many signals have been seen (Figure~\ref{fig:pivot}a).

\begin{definition}[Weight; intrinsic prediction]\label{def:expected}
  Let $y=F(x,z)$ be the responses of a system, or of any part of it such as a head, to its input $x$, with input Jacobian $\bJ=\partial_xF$. A \textbf{weight} at $(x,z)$ is one or more of the system's variables $\mu$ with $\partial_\mu\bJ(x,z)\neq0$: inputs, internal variables, or variables computed within a step, such as a gate's pre-activation or an attention logit. It has \emph{leverage} along $E(x,z):=\im\big(\partial_\mu\bJ(x,z)\big)^\intercal$, the input directions on which it changes $\bJ$. Several variables form one weight when they share a zero, or when something in the system moves them together; a bias the analyst adds across variables that do neither, such as on one token's logit in every head, is a \emph{probe} of their sensitivity, not a weight. Fixed parameters, including those networks call weights, are not variables.

  The \textbf{intrinsic prediction} $\hat x(z)$ is the input nearest the arriving input $x_t$ at which changing the weight, in each of its variables, moves the responses least; variables that disagree on it have no joint frame. The intrinsic prediction and the weight form a \textbf{frame}. We say the system \emph{expects} its intrinsic prediction. The frame \emph{applies} along $E:=E(\hat x,z)$, the leverage at $\hat x$, when $\partial_\mu F(\hat x,z)=0$ at every setting of the weight near its present one, so that the weight leaves the response at $\hat x$ unchanged; the wander (\S\ref{sec:mixing}) measures how far this holds. With $\partial_\mu$ stacking the derivatives in each variable, the weight moves the responses in proportion to the residual:
  \begin{equation}\label{eq:weightres}
    \partial_\mu F(x,z)=\partial_\mu\big(\underbrace{\bJ(\hat x,z)}_{\mathclap{\textstyle\text{gain }\Gamma(\mu)}}\big)\,\underbrace{\big(x-\hat x(z)\big)}_{\textstyle\text{residual}}+O\big(\|x-\hat x\|^2\big).
  \end{equation}
\end{definition}
\noindent
Only the residual's part along $E$ enters Eq.~\eqref{eq:weightres}, so the centre is fixed along $E$ alone, and the arriving input gives it:
\begin{equation}\label{eq:measure}
  \hat x=x_t-(\partial_\mu\bJ)^+\,\partial_\mu F(x_t,z),
\end{equation}
which is one Gauss--Newton step from the arriving input, exact to first order; iterated, it measures every frame that has no closed form (Appendix~\ref{app:measure}). Neither the centre nor the response there, $H$, the \emph{held value}, changes with the weight near its present setting, so the weight acts only through the gain: about its centre the response is $H$ plus the gain times the residual, as for the running average. Recall the balance: how far the beam tips, when the sensitivity changes, is proportional to the difference of the masses.

The input $\hat x$ is a prediction because the system weighs its input against it, along $E$, and intrinsic because the system's responses fix it. A frame is relative to a weight and to the part of the responses measured, so a system with many weights has many frames, each a zero that residuals are measured from and units for how much they count, fixed by the system's responses alone.

\paragraph{Where the intrinsic prediction lives.}
The intrinsic prediction is an input to the part measured, the whole network or a layer, block or head, whose input comes from earlier layers; since the analyst does not choose it, it need not be a linear readout of any activation. Its tracking is measured the same way (Definition~\ref{def:ksig}). What a deep head's centre tracks depends on what earlier layers make of a cause, and may be a combination of causes that no single perturbation isolates: tracking at a deep head is a property of the path that ends there (\S\ref{app:comp}). The centres measured in \S\ref{sec:results} are frames for earlier tokens, or in occurrence time, and do not depend on the arriving input. 

\begin{widefigure}[t]
  \centering
  \includegraphics[width=0.92\textwidth]{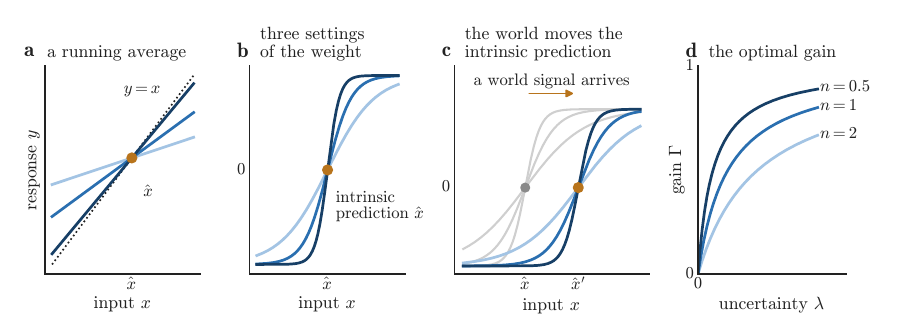}
  \Description{Four panels. Lines of a running average at different weights crossing at one point; response curves at three settings of a weight passing through one point; the curves translated when a signal moves that point; and the optimal gain rising with uncertainty.}
  \caption{\textbf{The intrinsic prediction and the weight.} \textbf{(a)} A running average: lines of different weight cross at the intrinsic prediction (ochre dot), its estimate before the input arrives; dotted, $y=x$. \textbf{(b)} A response at three settings of the weight; every curve passes through the intrinsic prediction. \textbf{(c)} A world signal moves the intrinsic prediction and translates the curves (grey, before). \textbf{(d)} The optimal gain $\lambda/(\lambda+n)$ against the modelled uncertainty $\lambda$ (Eq.~\eqref{eq:kgain}).}
  \label{fig:pivot}
\end{widefigure}

\subsection{Knowing: intrinsic predictions that track}
\label{sec:knowing}

Knowing is meant in a minimal sense: intrinsic knowledge, an intrinsic prediction that tracks, at the present state and along the directions where its frame applies. A system can hold knowledge without knowing: a person who reads a map and never checks it against the road, a network whose state holds a prediction that tracks while its centres do not, or a planner that consults an accurate forward model without weighing its input against it.

\begin{definition}[Knowing]\label{def:ksig}
  Let $\hat x$ be the system's intrinsic prediction and $E$ the directions along which its frame applies (Definition~\ref{def:expected}), for a given weight and part of its responses. For a cause $u$, let $\partial_u\hat x_t$, with $\hat x_t:=\hat x(z_t)$, be the intrinsic prediction's response to the cause, with the acts clamped and the arriving input held at its actual value, so that the derivative runs through the state alone.

  With $P_E$ the projection onto $E$, the system \textbf{knows} the cause along a direction $e$ to the degree its intrinsic prediction tracks it within $E$,
  \[
    \knw^{\hat x}_u(e):=1-\frac{\|P_E\,(\partial_ux_t-\partial_u\hat x_t)\,e\|^2}{\|P_E\,\partial_ux_t\,e\|^2}.
  \]
  For $u$ a source of the world, the system knows the world along $e$ to that degree.
\end{definition}

\noindent
Definitions~\ref{def:corr} and~\ref{def:ksig} give four cases: (1) \textbf{knowing}, when the intrinsic prediction tracks; (2) \textbf{extrinsic} knowledge, when a prediction tracks but is not the system's intrinsic prediction, like a thermometer; (3) an intrinsic prediction that does \textbf{not track}, as a filter's after its world has changed; and (4) neither, as in a stopped clock. 

A system knows a source of the world only when the trace the source leaves in its state moves the intrinsic prediction; such a system is \emph{world-referenced} (Appendix~\ref{app:open}). A filter whose gain is a fixed parameter, $\Gamma_0$, reports $(\bI-\Gamma_0)p+\Gamma_0x$: nothing in it can change the gain, so it has no weight and no intrinsic prediction, and its knowledge is extrinsic. A fixed gain compares, but nothing in the system sets how much the comparison counts, so no input is singled out as the one whose effect does not depend on it: the reference point would be the analyst's choice. A filter whose gain follows its uncertainty, a variable of its state, has a weight, which makes its prediction $p$ an intrinsic prediction, and it knows to the extent that $p$ tracks.

\subsection{The gain}
\label{sec:conf}

The gain sets how much the input counts against the intrinsic prediction. What gain is optimal? Let the input be a signal plus noise, and let the system estimate the signal from its residual. Along a direction where its uncertainty about the signal is $\lambda$ and the input's noise is $n>0$, the best linear estimate passes $\lambda/(\lambda+n)$ of the residual (Appendix~\ref{app:open}): much when the system is unsure or the input reliable, little when it is sure or the input poor. For a response that mixes the input with the intrinsic prediction, as this estimate and a mixing element do, the weight is \emph{open} along a direction when its gain there is $1$, passing the input in full, and \emph{closed} when it is $0$; for other responses only changes of the gain, more open or more closed, have a meaning. Certainty closes the weight (Proposition~\ref{prop:open}): for covariances $\bP$ of the intrinsic prediction's error and $\bN$ of the input's noise, the optimal gain $\bP(\bP+\bN)^{-1}$ passes $1/(1+\theta_i)$ of the input along each eigenvector of $\bN\bP^{-1}$, with $\theta_i$ the ratio of the noise's variance to the system's uncertainty there, which grows as the system grows sure; near certainty a little doubt reopens the weight most (proof in Appendix~\ref{app:open}). In predictive coding the weight is the precision of prediction errors \citep{feldman2010}.

\paragraph{Calibration.}\label{sec:ground}
Inverted, a gain says how confident the system is in its intrinsic prediction. Along a direction $w$ with gain $\Gamma_w$ and input noise $n_w$, it implies the uncertainty $\hat\lambda_w=n_w\Gamma_w/(1-\Gamma_w)$, whether or not the system computes any uncertainty. This is a confidence taken from the system's responses, not from a further output, and without the intrinsic prediction's actual error; only the input's noise enters. The gain is \emph{calibrated} to the extent that $\hat\lambda_w$ matches $\lambda^*_w$, the actual variance of the intrinsic prediction's error, and the system is \emph{overconfident} when $\hat\lambda_w<\lambda^*_w$, its gain more closed than its errors warrant (Proposition~\ref{prop:open}(iv)). A system can be calibrated and track nothing, or track and be overconfident. \emph{Hallucination}, an answer that contradicts its source \citep{maynez2020faithfulness,ji2023survey}, is predicted to show both failures: the answer does not track the document, and its sensitivity to the document, the gain whenever a frame applies, is lower than the document warrants. In Experiment~\ref{exp:hallu} the sensitivity and the tracking are one derivative, so the two failures are measured together.

\section{Built-in frames}
\label{sec:mixing}

Which systems have intrinsic predictions? Systems that compress what they receive are a natural place to look. To \emph{fold} a stream is to compress a sequence of inputs, as they arrive, into a state of fixed size, as a fold in functional programming reduces a sequence to one value. A running average folds its signals into a mean, a recurrent network folds inputs into its hidden state, and an attention head, for each query, folds the context into one output. A state of fixed size cannot keep every input, so each input counts only in part, \emph{mixed} with what the state holds. Mixing in proportions set by a gain compares the input with what is held, and the comparison has a point at which the gain does not matter, an input that brings exactly what is held: the \emph{centre}. A variable that sets the gain is a weight (Definition~\ref{def:expected}); a gain fixed once and for all has none, and so no centre. Modern architectures fold their streams by mixing, so they have frames built in.

\paragraph{The mixing form.}
When an element mixes the content of an input with what it already holds,
\[
  \underbrace{o}_{\text{output}} \;=\; \underbrace{H}_{\text{held value}} \;+\; \underbrace{\gamma}_{\text{gain}}\,\big(\underbrace{C}_{\text{content}} \;\;-\;\; H\,\big),
\]
the computation supplies the frame, which we call \emph{built-in}. Its weight is a variable the element computes, a gate's pre-activation or an attention logit, and it reaches the gain but not what is held. Its centre is the input whose content equals what is held, $C(\hat x)=H$: there no response depends on the weight, at any value of it, so the frame is exact (the \emph{mixing lemma}, Lemma~\ref{lem:mix}, Appendix~\ref{app:mixtheory}). The weight reaches neither $C$ nor $H$, so $\partial_\mu o=\partial_\mu\gamma\,(C-H)$, which vanishes wherever $C=H$, and so does the derivative of every response computed from $o$. The held value $H$ is a term of the computation, the state from the step before or the average of the rest of the context; in the content's units the centre is $H$ itself, and we call $H$ the centre too (Figure~\ref{fig:headframe}).

\begin{widefigure}[t]
  \centering
  \includegraphics[width=0.92\textwidth]{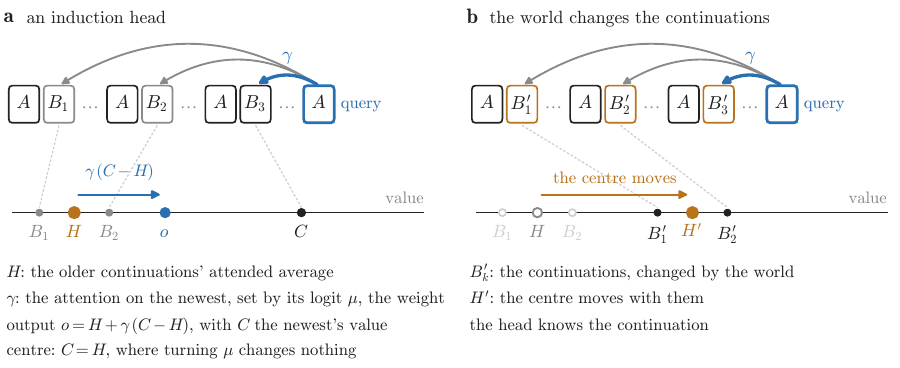}
  \Description{Two schematic panels of an induction head attending to earlier continuations of a trigger token, with the held average, the gain on the newest continuation and the centre marked; in the second panel the continuations change and the centre moves with them.}
  \caption{\textbf{An attention head is a frame.} \textbf{(a)} An induction head at the next occurrence of a trigger $A$ (the query) attends to $A$'s earlier continuations $B_k$. It holds $H$, the attended average of the older ones; its attention on the newest, $\gamma$, set by that token's logit, is the gain; its output is $o=H+\gamma\,(C-H)$, with $C$ the newest's value. The centre is the continuation the older ones predict, the input at which turning the logit changes nothing; in the values' units it is $H$ (ochre). \textbf{(b)} When the world changes the continuations, the centre moves with them: the head knows the continuation.}
  \label{fig:headframe}
\end{widefigure}

The scalar $\gamma$ is the element's gain on its content; the gain $\Gamma$ of \S\ref{sec:frame} is its input Jacobian at the centre, $\gamma\,\partial_xC$ when what it holds does not depend on the input. The weight moves $\gamma$ at the \emph{slope} $\partial_\mu\gamma$, which is $\gamma(1-\gamma)$ for a logit, so the frame exists except when the gain saturates at zero or one. An element's frame is also a frame of the whole network, for a weight on that element alone, whenever an input can realise its centre (Appendix~\ref{app:netframes}). Built-in frames can be measured exactly, every head's centre and gain in closed form at every token, and they are the system's own: the architecture fixes which frames there are, and the system sets each weight.

\paragraph{Key examples.}
\begin{enumerate}[label=(\roman*),leftmargin=*,labelsep=0.5em,itemsep=4pt,topsep=4pt]
  \item \textbf{A moving average}, with a rate $\alpha_t\in(0,1]$ that the system sets,
  \[
    \bar x_t=\bar x_{t-1}+\alpha_t\,(x_t-\bar x_{t-1}).
  \]
  Its weight is the rate, and its centre $\hat x=\bar x_{t-1}$ leaves its mean where it is.
  \item \textbf{A gated recurrent cell}, with forget gate $f$ and input gate $1-f$: a gated recurrent unit, or an LSTM with its gates coupled \citep{cho2014gru,greff2017odyssey}. Each unit $i$ updates
  \[
    h_{i,t}=h_{i,t-1}+(1-f_i)\,\big(\tilde h_i(x_t,h_{t-1})-h_{i,t-1}\big).
  \]
  It holds its state, its weight is its gate's pre-activation, and its centre is the input $\hat x$ with $\tilde h_i(\hat x,h_{t-1})=h_{i,t-1}$, which leaves its state where it is.
  \item \textbf{An attention head} at the current token $t$ \citep{vaswani2017attention}, with values $v_k=W_V^\intercal x_k$ and attention $\gamma_t$ on the current token,
  \[
    o_t=v_{<t}+\gamma_t\,(v_t-v_{<t}),
  \]
  where $v_{<t}$ is the other tokens' values averaged at their renormalised attention. It holds $v_{<t}$, its weight is the current token's logit, and its centre is the token $\hat x_t$ with $W_V^\intercal\hat x_t=v_{<t}$. 
  \item\label{ex:induction} \textbf{An induction head} is the same head with time counted in the occurrences of a token, its \emph{trigger} (\S\ref{ssec:induction}): it holds the average of the trigger's earlier continuations, its weight is the logit on the newest, and its centre is the continuation whose value equals that average.
\end{enumerate}
Selective state-space channels, residual blocks under a layer normalisation and highway layers have the same form (Appendix~\ref{app:gates}). Each element expects what it holds, whether or not the world moves: a moving average expects $\bar x_{t-1}$, right only along directions in which the world is not expected to move.

\paragraph{Probes across heads.} A bias on the logits on a document's record in every head and layer (Experiments~\ref{exp:hallu} and~\ref{exp:heads}) sets many gains at once, but nothing in the network moves those logits together, so it is a probe, not a weight. Its zero has no closed form: it is found by iterating Eq.~\eqref{eq:measure}, and is a shared centre only when the elements the bias reaches roughly agree on what to expect. The \emph{wander} measures how far they disagree: how far the zeros at different settings of the bias lie from the centre, in units of the input's spread; the probe finds a shared centre when it is below one (Appendix~\ref{app:measure}).

\paragraph{The convex limit.}\label{par:convex}
A softmax head's centre is an average, with positive coefficients, of the values it attends to. At fixed attention, then, it can move with a cause only as a positive average of what those values do: it cannot reproduce a prediction that combines past values with coefficients of opposite signs, as an oscillator's does, or extrapolates them, as a trend's does. This is the \emph{convex limit} (Proposition~\ref{prop:convex}, Appendix~\ref{app:mixtheory}); for the oscillator of Experiment~\ref{exp:spec} no positive average of past readings tracks beyond $\knw=\tfrac12$: the oscillator turns by $45^\circ$ a step, so, pooled over an innovation one to three steps back, every earlier reading's response lies $45^\circ$ to $90^\circ$ to one side of the token's, and a positive combination keeps at most $\cos^245^\circ=\tfrac12$ of it. Attention that responds to the values, and values computed through earlier layers, loosen it, so for a trained head it is a prediction to test. A combination of heads with signed coefficients escapes it, as when a network fits a model in context (Appendix~\ref{app:netframes}).

\paragraph{Which heads come to know.}\label{par:weigh}
Whether a head's centre tracks depends on two things: which items it attends to and how much each counts, and what its value map passes from each, since the centre is an average of values, not of tokens. A head \emph{weighs} at a query when the items it attends to are evidence about one quantity and its attention is spread over several of them, with none near zero or one. It \emph{selects} when its attention is set by a match of address, to pick what it copies: mostly on one item, often saturated open, as a head that copies a token forward does, or on items about other quantities, as a head that retrieves by an address does. Whether a head weighs or selects is decided from its attention alone, so it can predict whether the centre tracks.

A head that weighs evidence about one quantity has a centre that is a positive average of things the quantity moves, so it tracks the quantity as far as those items do, when its value map passes what they carry; a head that selects tracks only if the item it picks carries the cause. Whether a head comes to weigh, and whether its attention follows the evidence's reliability and age as the optimum's does (\S\ref{sec:conf}), is set by training; \S\ref{sec:induction} tests both.

\section{Composition, explanation and understanding}\label{app:comp}\label{sec:compose}

How does knowledge compose along the paths by which a cause reaches the input? We propose that explanation is structured knowledge, and understanding is structured knowing: knowledge, or knowing, of a cause that runs through the mechanism by which the cause reaches the input.

\subsection{Composition of knowledge}\label{ssec:composition}

The input has many interacting causes: they act on one another and combine in variables on the way, so the paths from the causes to the input form a graph. A model posits part of that graph, which causes act on which and through which variables; experiments test it one link at a time, moving one cause while clamping the rest. Knowledge of a cause can run through the variables a model posits, or reach the input some other way.

An \emph{intermediate} is a set $m$ of such variables, outside the system, none of which causes another, such as the world's state at one step, one stage of a mechanism, or a text another system wrote. A cause moves it by $\mathbf M_u:=\partial_um$. Its ignorance $\ign_m:=\partial_mr_t$ and its tracking $\knw_m$ are those of Definition~\ref{def:corr} with $m$ in place of $u$, taken along the directions the causes can move it. The paths from $u$ to the input split into those through $m$ and those around it, and a superscript ${\setminus m}$ marks a response along the paths around it.

Ignorance is a derivative, so it follows the paths: it obeys the chain rule along a path and sums over parallel paths. Tracking, a ratio of norms, does neither, so composition is stated for ignorance and carried to tracking. Everything below applies to knowing, since $P_E(\partial_ux_t-\partial_u\hat x_t)$ is also a derivative. The result says when knowing a cause comes down to knowing an intermediate on its way, and when the end-to-end degree hides which way the knowledge went.

\begin{proposition}[Composition]\label{prop:comp}
  For every cause $u$ and intermediate $m$, the ignorance splits into the part through $m$ and the part around it:
  \[
    \ign_u=\underbrace{\ign_m\,\mathbf M_u}_{\text{through }m}+\underbrace{\ign_u^{\setminus m}}_{\text{around }m}.
  \]
  \begin{enumerate}[label=(\roman*)\;,leftmargin=*,itemsep=0pt]
    \item \emph{In series, knowing the cause is knowing the intermediate.} If every path from $u$ to the input and to the system's state passes through $m$, only the first term remains: $\ign_u=\ign_m\mathbf M_u$, and $\knw_u(e)=\knw_m(\mathbf M_ue)$, along the direction the cause moves $m$.
    \item \emph{Traces can stand in for the intermediate.} If $u$ reaches the input only through $m$, but has also left traces in the system's state that avoid $m$, then $\ign_u=\ign_m\mathbf M_u-\partial^{\setminus m}_up_t$: the prediction can make up, through those traces, for what it misses through $m$.
    \item \emph{In parallel, the routes can cancel.} In general $\ign_u$ can vanish while both terms are large, so the end-to-end degree does not say which route the knowledge took.
  \end{enumerate}
\end{proposition}
\noindent\emph{Sketch.} A closed-loop Jacobian sums, over the paths from cause to effect, the products of one-step Jacobians; the paths that meet $m$ meet it once and contribute $\ign_m\mathbf M_u$ (Appendix~\ref{app:compproofs}).

By (i), knowledge of an intermediate is knowledge of every cause that moves it and reaches the system in no other way, but not conversely: a reader whose answer tracks a document's value has knowledge of whatever set that value, and none that tells those causes apart. This is how the paper measures knowledge of the world's state, through its sources. By (ii), full knowledge of $u$ can run \emph{through} $m$, \emph{around} it, following traces $u$ left earlier, or by a mixture; the end-to-end degree cannot tell these apart, but $\knw_m(\mathbf M_ue)$ and the term $\partial^{\setminus m}_up_t$ can. A text the reader read earlier, which does not change the world it now meets, lies on the route from a cause to the reader's prediction but not on the route to its input, so the reader has knowledge through it as far as the text's dependence on the cause, times the reader's on the text, matches the world's (Appendix~\ref{app:compproofs}).

\subsection{Explanation and understanding}
\label{app:understanding}

Two predictions can track the same cause for different reasons. Asked where $A$ leads in two steps, a network can follow $A$'s statement to $B$ and $B$'s to $C$, or read a shortcut statement that says where $A$ leads in two steps. Both answers track $A$: change $A$'s statement, with the shortcut changed to agree, and both move. Change $B$'s statement alone and only the first moves, and only the first can answer for a chain it has never met together; the second has learned a shortcut \citep{geirhos2020}. Knowledge cannot tell the two apart; Proposition~\ref{prop:comp}(ii) can.

\begin{definition}[Explanation; understanding]\label{def:understand}
  Let a cause $u$ reach the input only through an intermediate $m$, which $u$ moves by $\mathbf M_u$, and let a prediction $p$ have knowledge of $u$ along a direction $e$. 
  
  The prediction holds an \textbf{explanation} of how $u$ reaches the input along $e$ to the degree that it tracks $m$ itself, moved alone along the direction in which $u$ moves it,
  \[
    \knw_m(\mathbf M_ue)=1-\frac{\|\ign_m\mathbf M_ue\|^2}{\|\partial_mx_t\,\mathbf M_ue\|^2}.
  \]
  To that degree its knowledge of $u$ runs \emph{through} $m$. The explanation \emph{extends} to the other directions $m$ can move along to the degree that $p$ tracks $m$ along them. 
  
  The system \textbf{understands} how $u$ reaches its input when its intrinsic prediction holds such an explanation, to the degree
  \[
    \knw^{\hat x}_m(\mathbf M_ue)=1-\frac{\|P_E\,(\partial_mx_t-\partial_m\hat x_t)\,\mathbf M_ue\|^2}{\|P_E\,\partial_mx_t\,\mathbf M_ue\|^2},
  \]
  with $P_E$ as in Definition~\ref{def:ksig}.
\end{definition}

\noindent
In the square of Figure~\ref{fig:square}a, knowledge of $u$ is how nearly the square commutes; an explanation is how nearly the smaller square from $m$ commutes, along the direction in which $u$ moves $m$. Each numerator above is a square's failure to commute. A prediction whose knowledge runs around $m$ has $\knw_m=0$, however much knowledge of $u$ it holds; one whose knowledge runs only through $m$ has an explanation as full as its knowledge. Moving $m$ alone, with $u$ held fixed, is a controlled experiment: left alone, the world moves $m$ and $u$'s other routes together, and the analyst separates them, as Definition~\ref{def:corr} does by clamping the system's acts.

Explanation and understanding relate to each other as knowledge and knowing do. An analyst can find an explanation in any prediction that has one; the system understands only insofar as its intrinsic prediction holds it. The difference shows from the inside: when $m$ is moved alone, a system that understands is not surprised, since its intrinsic prediction moves as the input does, while one that holds the explanation only in a readout meets the change as news.

Two tests separate the routes.
\begin{enumerate}[label=(T\arabic*),leftmargin=*,labelsep=0.5em,itemsep=2pt,topsep=3pt]
  \item \textbf{Move the intermediate alone.} With $m$ moved along $\mathbf M_ue$, a prediction whose knowledge runs around $m$ has $\knw_m=0$, and one whose knowledge runs through $m$ tracks.
  \item \textbf{Recombine familiar parts.} For causes that act on the residual only through $m$, along any curve $\mathcal C$ of values of $m$ the residual changes by $\int_{\mathcal C}\ign_m\,dm$, however the change of $m$ was produced. A prediction whose knowledge runs through $m$ therefore keeps tracking whenever $m$ stays within the range it has knowledge of, even for combinations of causes never met together. Getting a new case right because one has met its parts is the ordinary mark of understanding, and its absence in trained networks is the failure of systematic generalisation \citep{lake2018}.
\end{enumerate}
Experiment~\ref{exp:twohop} (\S\ref{ssec:twohop}) applies the tests to transformers that answer two-hop questions about statements in their context.

\paragraph{Related accounts.} Definition~\ref{def:understand} follows the interventionist account of explanation \citep{woodward2003} and of mechanism \citep{machamer2000}, stated for a system's tracking; the decomposition is that of causal mediation \citep{pearl2001}, applied to the residual's response.

\section{Knowing in trained networks}
\label{sec:induction}\label{sec:results}

When does a centre track? Section~\ref{sec:mixing} claims that it does when its head weighs evidence about a cause that an average can estimate. Induction heads show that knowing arrives with weighing (\S\ref{ssec:induction}); across heads, most that weigh come to know and few that select do (\S\ref{sec:track}); trained gains are close to optimal, and they mark the answers that contradict their document (\S\ref{ssec:calib}); and an answer holds an explanation when the chain of statements is its only route (\S\ref{ssec:twohop}). A network that fits a model of its context needs gains of both signs, and reaches a cause beyond any head's average by combining heads downstream (Appendix~\ref{ssec:fit}).

A centre's tracking is measured from the head's attention and values. What does the framework predict, that attention analysis does not? Its predictions are dissociations: attention without knowing, knowing without an induction pattern, and attention by age that the induction score (a head's attention to what followed earlier occurrences of the current token) does not imply (Experiment~\ref{exp:induction}); optimal attention with averaged centres (Experiment~\ref{exp:calib}); and the convex limit (Experiments~\ref{exp:induction} and~\ref{exp:spec}).

\paragraph{Methods.}
\begin{itemize}[leftmargin=*,itemsep=1pt,topsep=3pt]
  \item \textbf{Results.} Headline numbers in the text, ranges over seeds, against the optimal system when there is one; Appendix~\ref{app:setups} and the released code give the set-ups, each experiment's table the rest, and the release three follow-up analyses the article does not report.
  \item \textbf{Which frames.} Fixed in advance: every head, every head of a layer, the head a stated score picks out, all heads weighted by their slope $\gamma(1-\gamma)$, or, as a probe, a bias on one token in every head and layer.
  \item \textbf{Controls.} The same networks untrained, except for Qwen's induction heads.
  \item \textbf{Tracking.} From finite changes of the cause replayed through the context, such as swaps of tokens, in place of derivatives.
\end{itemize}

\subsection{Lookup: induction heads in occurrence time}
\label{ssec:induction}

An induction head, at a token A, attends to the tokens that followed A before and copies them \citep{elhage2021framework,olsson2022induction}. With the current token as the input it has no frame: its attention on the token itself is about zero, its gain closed. Two adjustments make it the mixing lemma's case.
\begin{enumerate}[label=(\arabic*),leftmargin=*,labelsep=0.5em,itemsep=1pt,topsep=3pt]
  \item \textbf{Mixing at the query.} Attention keeps every token and mixes them only when a query looks, so a head's frame is taken at a query: the input is a token the query attends to, and the weight is the query's logit on it.
  \item \textbf{Occurrence time.} The query A picks out a stream, the continuations of A. A is their \emph{trigger} \citep{bietti2023birth}: time ticks when A recurs, \emph{occurrence time}, unlike \emph{token time}, which ticks with every token.
\end{enumerate}
With both adjustments it is example~\ref{ex:induction} of \S\ref{sec:mixing}, with held value $v_{<\tau}$, the head's average of the older continuations: the head expects the pattern to persist.

\experiment{exp:induction}{Induction heads expect the pattern to persist}
Two-layer transformers predict the token after each trigger in random sequences in which each trigger's continuation follows a rule in occurrence time: fixed, noisy, drifting, alternating between two tokens, or drawn from three tokens without repeating the last; for each rule the optimal prediction and the best linear coefficients by age are known. Tracking (Definition~\ref{def:ksig}) is measured on the head's centre through its value map. Beside it is the \emph{attended average}, the head's attention over the continuations taken as a distribution over their tokens, which tracks whenever the head attends to them and so assumes that the value map passes them (Appendix~\ref{app:setups}).

\emph{Knowing arrives at the phase change.} The mixing lemma's form holds to rounding at every checkpoint (Figure~\ref{fig:induction}, top strips). Untrained, a head's centre barely tracks. The induction heads form abruptly \citep{olsson2022induction}, their centres begin to track the trigger's continuation in the same interval, and by the end of training they track it about as well as the optimal predictor, $\knw=0.95$--$0.96$ against $1.00$ when the continuation is fixed and $0.88$--$0.92$ against $0.96$--$0.98$ when it is noisy, as does the network's prediction (Table~\ref{tab:num:induction}).

\emph{Attention by age matches the optimal coefficients.} When the continuation is noisy, the heads weigh the earlier continuations about equally, as counting requires; when it drifts, by recency, close to the optimal filter's coefficients.

\emph{No induction heads form when copying the newest continuation hurts.} Under alternation and the rule without repeats no induction head formed, even with three times the training. The rule without repeats needs a negative coefficient on the newest continuation, which no head can give (the convex limit, \S\ref{par:convex}); alternation needs only the one before it, within the limit, so the limit does not explain why no head forms there.

\emph{Attention and knowing come apart.} Induction heads trained on the fixed and noisy rules, run on sequences of the rule without repeats, keep their induction pattern, but their centres move against the change. A value map made blind to the continuation's identity leaves attention unchanged, yet the head no longer knows the continuation, nor, with every induction head so treated, does the network. When every trigger shares one continuation, first-layer heads with no induction pattern, even untrained ones, track it (Figure~\ref{fig:attknow}; Table~\ref{tab:num:attknow}).

\emph{Pretrained language models.} Over the pretraining of two Pythia models \citep{biderman2023pythia}, on the same task with one-token words, the induction heads form between 512 and 1,000 steps and their centres come to track the continuation, nearly fully when it is fixed and most of the way when it is noisy, before falling, with the induction score, later in Pythia-70m's pretraining (Figure~\ref{fig:induction}). On ordinary text, at the token before a name the passage has used before, induction heads weigh the earlier continuations and their centres know the name: all four induction heads of Pythia-70m, five of Pythia-160m's sixteen, and four to six of Qwen2.5-0.5B's fifteen, in its layers 16 and 23; most heads that know there weigh (Figure~\ref{fig:weighselect}b; Table~\ref{tab:num:attknow}). Qwen's strongest induction heads weigh the continuations without knowing them, since their value maps do not pass the name.

\begin{widefigure}[tbp]
  \centering
  \includegraphics[width=0.92\textwidth]{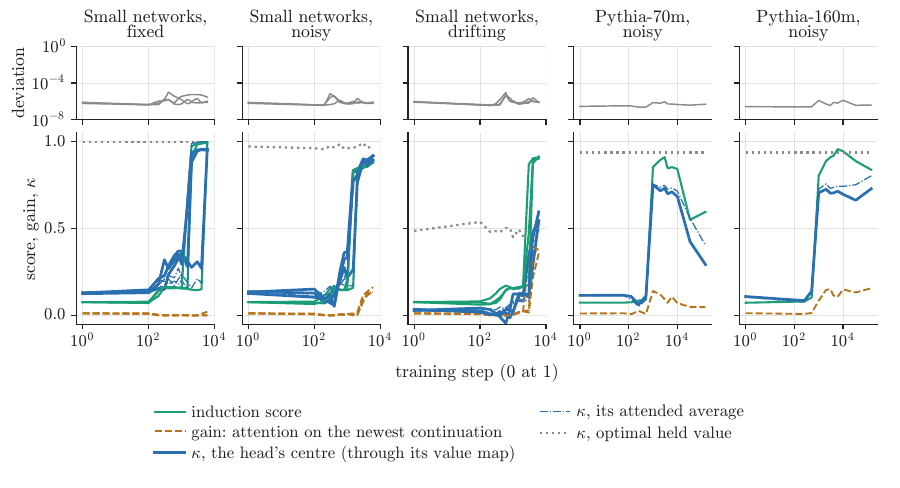}\\[4pt]
  \includegraphics[width=0.92\textwidth]{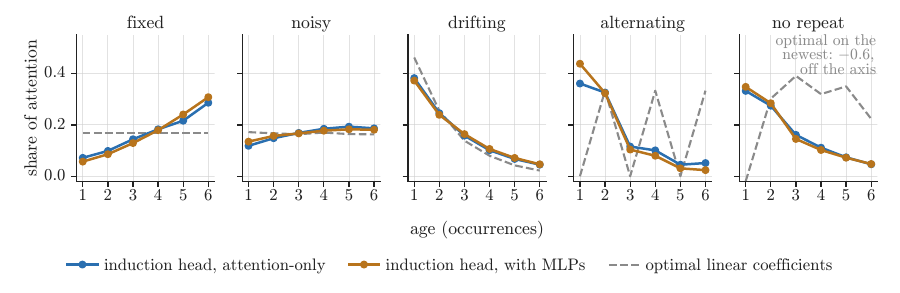}
  \Description{Top: line plots over training, in small transformers and over Pythia's pretraining, of the induction head's deviation from the mixing form, its induction score, its gain and its centre's tracking of the continuation. Bottom: the head's attention over earlier continuations by age, against the optimal coefficients.}
  \caption{\textbf{A frame from the start; knowing at the phase change} (Experiment~\ref{exp:induction}). \emph{Top}: over training in the two-layer attention-only transformers (one line per seed) and over Pythia's pretraining (noisy rule). Strips: the largest relative deviation of a head's output from the mixing lemma's form, at most $10^{-4}$. Below: the induction head's induction score; its attention on the newest earlier continuation, its gain; and its centre's tracking of the continuation (through its value map; dash-dotted, the attended average), against the optimal predictor's (dotted). \emph{Bottom}: the induction head's attention over the trigger's earlier continuations by age, against the optimal linear coefficients (dashed), without (blue) and with (ochre) multilayer perceptrons. Under the rule without repeats the optimal coefficient on the newest is negative, off the axis. When no induction head forms, the curve is the layer-two head with the highest induction score.}
  \label{fig:induction}
\end{widefigure}

\begin{widefigure}[tbp]
  \centering
  \includegraphics[width=0.92\textwidth]{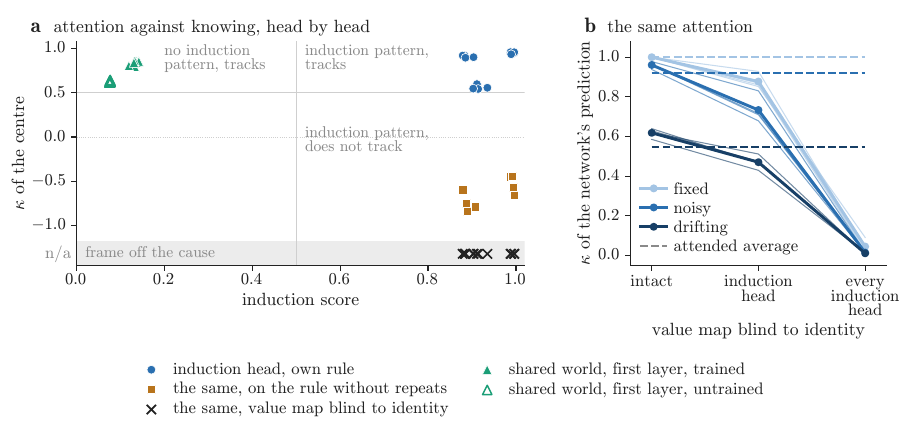}
  \Description{Two panels. A scatter of heads by induction score against the tracking of their centres, in four regions; and lines showing the network prediction's tracking when the induction head's value map, then every induction head's, is made blind to identity.}
  \caption{\textbf{Attention and knowing come apart} (Experiment~\ref{exp:induction}). \textbf{(a)} Each head by its induction score and its centre's tracking $\kappa$ (Definition~\ref{def:ksig}, through the head's value map). Blue, induction heads on their own rule (fixed, noisy, drifting); ochre, the same heads on the rule without repeats; crosses, with the value map made blind to the continuation's identity, where the frame no longer applies along the cause (grey strip); triangles, first-layer heads when every trigger shares one continuation, trained (filled) and untrained (open). \textbf{(b)} $\kappa$ of the network's prediction (solid; thin lines, single networks) as the induction head's value map, then every induction head's, is made blind to identity, with attention unchanged; dashed, the induction head's attended average.}
  \label{fig:attknow}
\end{widefigure}

\textbf{At the phase change an induction head comes to attend to a trigger's several earlier continuations, evidence about one quantity, and its centre then tracks the continuation; in the small networks its attention by age is close to the optimal coefficients. When copying the newest continuation hurts, no induction head forms.}

\subsection{Which heads track}
\label{sec:track}\label{ssec:spec}

A network need not make every centre track; those that do should track the causes it needs.

\experiment{exp:spec}{Not every centre tracks} A causal transformer of two blocks of four heads receives three independent streams, interleaved: a \emph{drifting stream} (an AR(1) process with persistence 0.95), a damped oscillator and pure noise. Each observation arrives as two tokens, one announcing its stream and one carrying its reading, and the network predicts each reading from the announcement, about as well as the optimal filter. A head's centre for a reading token is in closed form (Appendix~\ref{app:gates}).

\emph{A few heads track.} Untrained, no centre tracks any stream. After training, a few of the eight heads have a centre that tracks the drifting stream most of the way, with a gain on the newest reading close to the optimal filter's. Removing every head whose centre tracks the drifting stream takes the network's knowledge of it from $\knw=0.87$--$0.88$ nearly to nothing, $0.005$--$0.17$; removing as many heads that do not track it leaves $0.86$--$0.89$ (Table~\ref{tab:num:spec}).

\emph{The oscillator.} No head's centre tracks the oscillator, although the network predicts it about as well as the optimal filter: the heads that attend to it copy its newest readings, nearly saturated, and the prediction combines them downstream, so knowledge of the oscillator is extrinsic, held in the prediction; a probe, a bias on the oscillator's token in every head, finds a shared centre at few of its tokens, and one that does not track (Experiment~\ref{exp:compose}).

\emph{A gated recurrent network.} In a gated recurrent unit network trained on the same streams, each unit's frame for its gate is exact whenever its gain is unsaturated. Two in five units' centres track the drifting stream, and clamping them takes the network's knowledge of the drifting stream to nothing, while clamping as many other units costs about half of it. Unlike any head, a few units' centres also track the oscillator, since a unit's candidate takes in the other units' states (Table~\ref{tab:num:spec}).

\emph{Weighing predicts tracking.} If a head weighs items that a cause moves, and its value map passes them, its centre tracks the cause by construction; what training decides, and what is tested here, is which heads come to weigh and whether their value maps pass the items. With every head classed as weighing or selecting (\S\ref{par:weigh}) from its attention over the task's items, by a rule fixed in advance (Appendix~\ref{app:setups}), at the end of training nearly every weighing head in the induction networks, and most in the interleaved streams and at the second hop of two-hop questions whose statements repeat (Experiment~\ref{exp:twohop}), has a centre that tracks ($\knw>0.5$), and almost no head that selects does; untrained, almost none weighs and none tracks (Figure~\ref{fig:weighselect}; Table~\ref{tab:num:weighselect}). The exceptions are those the framework predicts: heads that weigh the oscillator never track it, by the convex limit (\S\ref{par:convex}), and just after the phase change heads that weigh a drifting continuation track only once their attention favours recent occurrences.

\begin{widefigure}[tbp]
  \centering
  \includegraphics[width=0.92\textwidth]{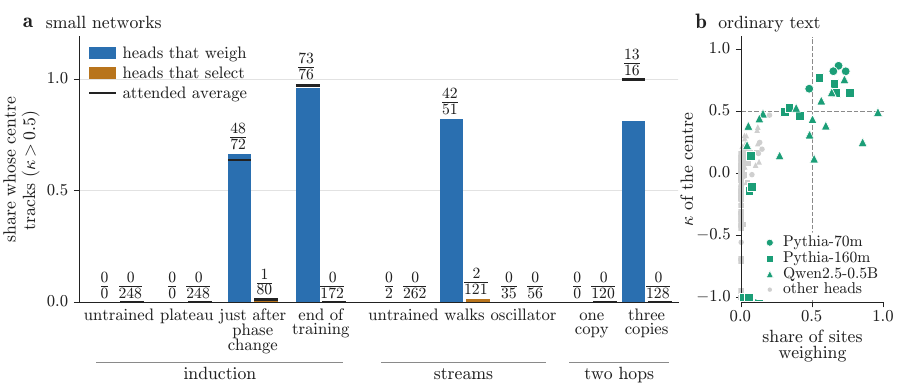}
  \Description{Two panels. Bars of the share of heads whose centre tracks, among heads that weigh and heads that select, at stages of training, for three streams, and at the second hop of two-hop questions with one or three copies of each statement; and a scatter of heads in pretrained models by how often they weigh against the tracking of their centres.}
  \caption{\textbf{Heads that weigh track; heads that select do not} (Experiments~\ref{exp:induction}, \ref{exp:spec} and~\ref{exp:twohop}). Heads are classed as weighing or selecting from their attention over the task's items, by a rule fixed in advance (Appendix~\ref{app:setups}); a centre, measured through the value map, tracks when $\kappa>0.5$. (a) Small networks: bars, the share of heads whose centre tracks, with counts; ticks, the same share by the attended average. Two hops: every head at the second hop, with each statement once, or three times with a fifth of the copies corrupted; the centre tracks the intermediate moved alone. (b) Pretrained models on ordinary text, at the token before a repeated name: each head's $\kappa$ against how often it weighs; induction heads coloured, shapes by model.}
  \label{fig:weighselect}
\end{widefigure}

\textbf{After training only a few heads' centres track, and the network's knowledge of a stream goes with them. Most heads that weigh track a cause whose best estimate is an average, and almost no head that selects does. Knowledge that no positive average can give is held in the network's prediction, not in any head's centre.}

\subsection{Calibration and hallucination}
\label{ssec:calib}\label{sec:transformers}\label{ssec:heads}\label{ssec:rhallu}
When tokens are noisy measurements of one quantity, the optimal estimate has an attention head's form exactly: the best prediction of the current token from the context, plus the optimal gain times the token's residual from it. A head computes it when its attention on the current token is that gain and its renormalised attention on the others matches that prediction's coefficients; its centre is then that prediction, its gain is calibrated (\S\ref{sec:ground}), and its logits are the tokens' log precisions when the quantity is fixed, falling with age too when it drifts (Proposition~\ref{prop:attkalman}): the Kalman update $p+K(x-p)$ is a head's mixing form, and $p$'s coefficients are positive and sum to one.

\experiment{exp:calib}{Attention as the optimal gain}
Twelve tokens carry noisy measurements of a latent quantity, fixed or drifting, each with its own noise level, which the token reports; small transformers are trained to report the latent at a final token, where the optimum is in closed form (Appendix~\ref{app:setups}). Every trained network comes very close to the optimal error. With one head, the attention follows the optimal coefficients in every seed; the head's centre for each token lies a small fraction of a \emph{spread}, the standard deviation of that token's input given the rest, from the best prediction of that token, and its gain is close to optimal, slightly overconfident. Untrained, the attention ignores the noise level. Under drift, trained attention follows the optimal recency, but the centre stays one average of the other tokens (Table~\ref{tab:num:calib}).

\textbf{When a head weighs measurements of one quantity and the optimum has attention's form, its trained gain is close to optimal and its centre sits on the best prediction; under drift its attention follows the optimal recency, but one average cannot be every token's best prediction, so the centres of old tokens lie up to about a spread and a half from it.}

\paragraph{Context against memory.}

A pretrained model holds a memory as well as a context, and the two can disagree. By the mixing lemma, a head's frame for its logit on a document's value has a centre: the input at which that value equals what the rest of the context says (Appendix~\ref{app:gates}). The answer's \emph{sensitivity} to the document's value is the derivative the gain is defined from: it is the gain whenever a frame applies, and stays a measure when the heads a probe reaches disagree and none does.

\experiment{exp:hallu}{A reader built for the purpose}
A transformer trained to report a record's value from a document, with a stated confidence, must also store the values of some keys: \emph{famous} keys, which, like famous facts, always have the same value and are sometimes asked when the document omits them (Appendix~\ref{app:setups}). When a famous key appears in the document with another value, it answers from memory: its sensitivity to the document's value is near zero, its answer does not track that value, and it states more confidence than on the items it gets right, which is hallucination in the sense of \S\ref{sec:conf} (Table~\ref{tab:num:reader}).

\textbf{A reader that answers against its document from memory lets the document count for almost nothing, tracks nothing there, and states high confidence.}

\experiment{exp:heads}{A pretrained reader: sensitivity to the document}
A pretrained model gives no such control over what it stores. Qwen2.5-0.5B \citep{qwen2024qwen25} and OLMo-2-1B \citep{olmo2025} answer questions from a short document; on \emph{conflicts} the document gives a key whose value the model gives correctly closed book a different value, and on \emph{distractors} a record for a similar name sits beside the target (Appendix~\ref{app:setups}). An answer \emph{leaves} the document when it does not give the document's value, the stored value on conflicts or the other record's on distractors, and \emph{follows} it otherwise.

\emph{Sensitivity to the document.} The answer's sensitivity to the document's value, measured by swapping candidate values into the record, is lower on the answers that contradict the document than on those that agree with it. On NQ-Swap \citep{longpre2021conflicts}, a standard knowledge-conflict benchmark, it marks the answers that contradict the document better than stated confidence and than a Lookback Lens detector trained on the same items \citep{chuang2024lookback}, in both models (AUROC $0.89$ for Qwen and $0.93$ for OLMo, against $0.78$ and $0.73$ for confidence and $0.74$ for the detector), and about as well as attribution by removal \citep{cohenwang2024contextcite} ($0.92$; Figure~\ref{fig:readerauroc}). It needs no training and no judgement of the answer, and since it responds to the document's content rather than its presence, it also marks misreadings from a distractor, which removing the document cannot reveal. On the answers that contradict the document a probe across the heads finds no shared centre: they disagree (Appendix~\ref{app:setups}; Table~\ref{tab:num:reader}).

\emph{A bias on the document.} A bias added to the logits on the document's value token in every head and layer, a probe, sets the sensitivity and with it the answer: a small positive bias turns nearly every answer given from memory into the document's, ordinary items do not move, and an equal bias on a token of the instruction changes far fewer answers.

\textbf{In pretrained readers, how much the document counts marks the answers that contradict it, and a bias that raises it decides them.}

\begin{widefigure}[tbp]
  \centering
  \includegraphics[width=0.92\textwidth]{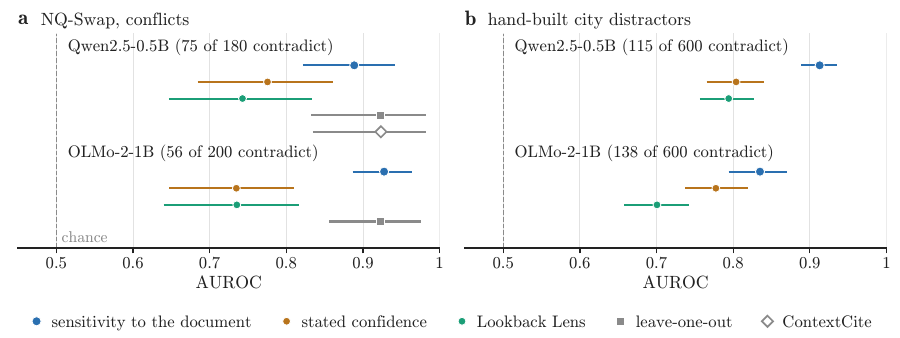}
  \Description{Two panels of dots with horizontal interval bars, one row per score, grouped by model (Qwen2.5-0.5B above, OLMo-2-1B below), AUROC from 0.45 to 1 with a dashed line at chance; left NQ-Swap conflicts, right hand-built city distractors. The sensitivity to the document is at or near the top in every group; stated confidence and the Lookback Lens lie lower; leave-one-out and ContextCite lie near the sensitivity on NQ-Swap.}
  \caption{\textbf{Sensitivity to the document marks answers that contradict it} (Experiment~\ref{exp:heads}). AUROC, with 95\% bootstrap intervals, for answers that contradict the document against answers that agree with it; dashed, chance. Blue, sensitivity to the document; ochre, stated confidence; teal, a Lookback Lens detector trained on the same items; grey, attribution by removal (square, leave-one-out; diamond, ContextCite). \textbf{(a)} NQ-Swap conflicts. \textbf{(b)} Hand-built city distractors, with no removal scores: removing the document cannot reveal a misreading from a distractor. Beside each model, how many answers contradict the document.}
  \label{fig:readerauroc}
\end{widefigure}

\subsection{Explanation: a chain of statements}
\label{ssec:twohop}

\begin{widefigure}[tbp]
  \centering
  \includegraphics[width=0.92\textwidth]{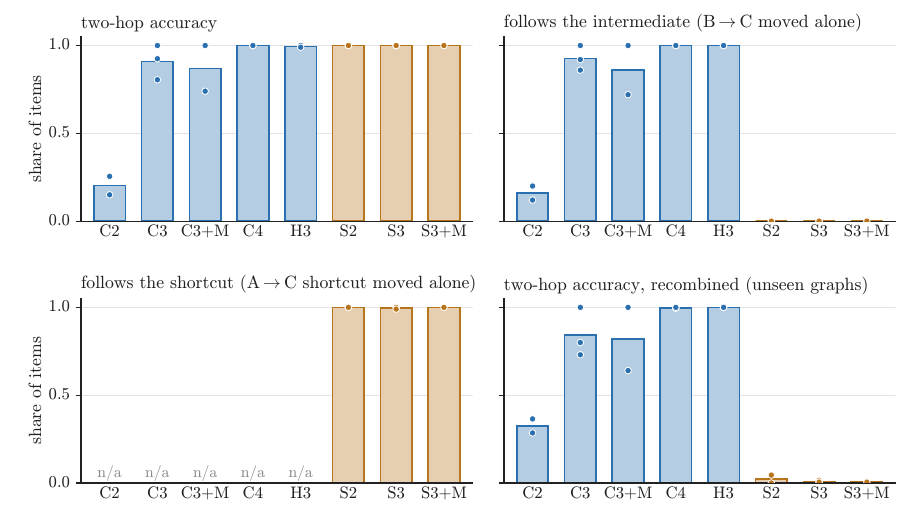}
  \Description{Four bar charts comparing networks trained on chains alone with networks given shortcut statements: two-hop accuracy, how often the answer follows the intermediate statement, how often it follows the shortcut, and accuracy on recombined questions.}
  \caption{\textbf{Through the intermediate, or around it} (Experiment~\ref{exp:twohop}; bars, the mean over seeds; dots, seeds). Blue, networks trained with the statements alone, where the chain is the only route; ochre, with shortcut statements as well. In reading order: accuracy on two-hop questions; how often the answer follows when only the intermediate statement is moved; how often it follows when only the shortcut is moved; and accuracy on recombined two-hop questions, without shortcuts, on structures never met in training. Chance is about $0.13$. C2--C4: chain only, two to four layers; C3+M: three layers with multilayer perceptrons; H3: three hops, four layers; S2, S3, S3+M: with shortcut statements.}
  \label{fig:twohop}
\end{widefigure}

Definition~\ref{def:understand} separates knowledge of a cause from an explanation of how the cause reaches the input, and tests (T1) and (T2) of \S\ref{app:understanding} measure the difference. A chain of statements in context sets every term by hand.

\experiment{exp:twohop}{Explaining a chain of statements}
A context lists statements about eight entities, each saying that $X$ leads to $f(X)$, with $f$ drawn afresh for each sequence so that it can be learned only in context, and then asks for $f(A)$ or for $f(f(A))$. For a two-hop question the cause is $A$'s statement, and the intermediate is the second hop's object, $C=f(f(A))$, which $B$'s statement sets: the cause reaches the correct answer, the input the network predicts, only through it. Small transformers are trained in two conditions: with the statements alone, where the chain is the only route, and with a shortcut statement for every entity as well, saying that $X$ leads in two steps to $f(f(X))$, which gives a route around the intermediate. Tracking is measured by changing the context: the cause, with its shortcut changed to agree; the intermediate alone; and the shortcut alone, finite swaps of statements standing in for the derivatives of Proposition~\ref{prop:comp} (Appendix~\ref{app:setups}). Two hops need three layers (Table~\ref{tab:num:twohop}).

\emph{Through the intermediate.} When the chain is the only route, every network deep enough answers through it. In most, a head at the question attends to $A$'s statement and writes $B$, and a later head attends from the same position to $B$'s statement, picked out by the first head's output \citep{elhage2021framework}; in the others, a head at $B$ in $A$'s statement carries $B$'s answer back. Either way, moving the intermediate alone moves the answer as often as the network is right, and when the network chains at the question the second head's attention, and the value it copies, follow the intermediate fully.

\emph{Around the intermediate.} Given shortcut statements, every network answers from the shortcut, and no chain forms. Changing the cause, with the shortcut changed to agree, as the world would change both, moves the answer fully: the networks have full knowledge of the cause. Moving the intermediate alone changes nothing; moving the shortcut alone moves the answer every time.

\emph{The two tests.} Test (T1), moving the intermediate alone, measures Definition~\ref{def:understand} directly and separates the two at once (Figure~\ref{fig:twohop}): in the chained networks the answer follows the intermediate moved alone on $0.72$--$1.00$ of the questions, at accuracy $0.74$--$1.00$, an explanation as full as their knowledge, and in the shortcut networks, with full knowledge, on none. Test (T2), recombination, separates them too: without shortcut statements the shortcut networks almost never answer two-hop questions ($0.00$--$0.04$), having no route to the answer, while the chained networks answer $0.64$--$1.00$ of them on structures never met in training.

\emph{Selecting.} The hop heads come to attend to their statements almost entirely, their gain saturated open: they select, so the explanation is held in the answer, not understood through their centres.

\emph{Weighing, and understanding.} When every statement appears three times and a fifth of the copies are corrupted, a hop meets several items of evidence about one statement. In each of the four of six such networks that learned two hops, the head that does the second hop spreads its attention over the copies of $B$'s statement, at the question in two and, in the other two, at $A$'s statements, from which a head carries $C$ back. Its centre, measured through its value map, then tracks the intermediate moved alone most of the way to what an ideal average of the copies reaches, and comes to do so as two-hop accuracy arrives; with one copy of each statement no head can weigh, and none tracks. Over every head at the second hop, 13 of the 16 that weigh track and none of the 128 that select does (Figure~\ref{fig:weighselect}); the other three weigh copies their value maps barely pass. These networks understand the chain (Definition~\ref{def:understand}), and they reach it by weighing. Repetition, not noise, makes the heads weigh: shown clean copies, they spread over them and track.

These are statements the network reads, so this measures an explanation of how a context's statements chain, not of a world (\S\ref{par:lm}); whether pretrained models chain facts held in their parameters is studied elsewhere \citep{yang2024latent,biran2024hopping,balesni2024twohop}.

\textbf{Transformers that answer two-hop questions about their context through the intermediate statement hold an explanation, in the sense of Definition~\ref{def:understand}, of how the cause reaches the answer: moving the intermediate alone moves their answer and, when they chain at the question, what the second head copies, and they answer new combinations of familiar statements. Given a shortcut, the same architectures answer around the intermediate, with knowledge of the cause as full and none of it through the intermediate, and both tests show the difference.}

\FloatBarrier
\section{Related work}
\label{sec:related}

The framework draws on two literatures: epistemology, whose cases test any account of knowledge (\S\ref{app:forms}), and machine learning, where most of its machinery is standard under another name (\S\ref{ssec:relml}).

\subsection{Theories of knowledge}\label{app:forms}

Ordinary talk of knowledge runs together four things that the framework separates: truth, tracking, an intrinsic prediction, and confidence. The cases philosophers use to test theories of knowledge each turn on one of these separations.

\paragraph{Truth is not knowledge.}
Russell's stopped clock \citep{russell1948} is right at one minute and tracks nothing, a Gettier case before \citet{gettier1963}. The word \emph{tracking} is Nozick's \citep{nozick1981}. His \emph{sensitivity} condition, that one knows only if one would have believed differently had the truth been different, and his \emph{adherence} condition, that one would still believe it were it true in slightly different circumstances, anticipated by \citet{dretske1971} and \citet{armstrong1973}, are both stated locally by Definition~\ref{def:corr}, with three changes: the counterfactual becomes a perturbation of a cause, the change of belief becomes the prediction's response, and knowing a proposition becomes a degree along a direction.

\paragraph{Knowledge follows causes, not implications.}
On tracking accounts one can know that an animal is a zebra, know that this implies it is not a painted mule, and not know that it is not a painted mule: knowledge is not closed under known implication \citep{dretske1970,nozick1981}. The framework has no propositions, and so nothing to close; it has the chain rule in place of implication. Knowledge of an intermediate passes to the causes upstream of it and in no other direction (Proposition~\ref{prop:comp}). Denying closure has a known price on Nozick's account: one can know that there is a red barn ahead without knowing that there is a barn \citep{kripke2011}. Here tracking a barn's colour and not tracking whether it is a facade are two degrees along two directions, not a failure of closure.

\paragraph{Nearby worlds and graded tracking.}
Some accounts ask instead that a belief be \emph{safe}: that it could not easily have been false, being true in the nearby worlds where it is held \citep{sosa1999,williamson2000,pritchard2005}. A derivative takes the nearest of nearby worlds, one cause at a time, and asks of the prediction that it move with the world there, not that it be true there: a thermometer reading two degrees high tracks without being right. \citet{roush2005} grades tracking by conditional probabilities and keeps closure by letting knowledge extend through known implication; here the grading is a derivative, and the chain rule takes closure's place.

\paragraph{Having knowledge is not knowing.}
Radford's examinee answers questions on English history correctly while taking himself to be guessing \citep{radford1966}. His answers track the dates, so he has knowledge, to the degree that they do. Whether he also knows turns on whether the answers are intrinsic predictions: whether he weighs what he later learns against them, so that a correction would surprise him. A guesser is not surprised, so he has knowledge without knowing, a verdict the traditional analysis reaches only by denying him belief.

\paragraph{Confidence is neither knowledge nor knowing.}
Bayesian theories grade belief as credence \citep{howson2006}, but someone all but certain that their lottery ticket has lost does not know it \citep{hawthorne2004}: the draw has left no trace in them. The nearest thing here to a credence is how far the weight has closed, which sets the units of the intrinsic prediction and varies independently of whether it tracks. A Kalman filter is Bayes' rule given its model; with a wrong model it stays coherent and confident, and its forecast need not track. A posterior can be attributed to many systems by choosing the model, as a prediction can be decoded from many by choosing the readout.

\paragraph{Belief.}
The framework has no beliefs. The nearest thing is the intrinsic prediction: the system's own, fixed by how it responds and not by what it says, and possibly false. Knowing, an intrinsic prediction that tracks, is then a belief that meets a further condition, with tracking in place of truth and justification; extrinsic knowledge needs no belief. Unlike knowledge in the traditional analysis, knowledge and knowing here are not factive: a prediction offset from the truth that moves with the world tracks it fully. Truth is then neither needed for knowledge nor, as the stopped clock shows, enough for it.

\paragraph{Reliability is not knowledge.}
Reliabilism counts a true belief as knowledge when the process that formed it is reliable \citep{goldman1976,goldman1979,goldman1986}, and \citet{armstrong1973} took a thermometer as the model of non-inferential knowledge; here a thermometer's reading is extrinsic knowledge. Reliability is a property of a process over the cases it meets, and historical accounts likewise fix content by what a state was selected or learned to indicate \citep{millikan1984,dretske1995}. Tracking is a derivative at the present state: history explains how a prediction comes to track, but does not define tracking. Nor does tracking need the certainty Dretske's information semantics asks of a signal \citep{dretske1981}; it is graded.

\subsection{Machine learning and estimation}\label{ssec:relml}

\paragraph{Probes, world models and knowledge in AI\@.}
Language models are often said to have world models because probes decode them from the state \citep{alain2017,hewitt2019control,belinkov2022probing} and interventions on the decoded variables change the output \citep{li2023,nanda2023linear,elazar2021}. In our terms decoding shows extrinsic knowledge (when the decoder is linear) and intervention shows that later computation uses it; neither shows that the model weighs its input against it. Searches for latent knowledge and standards for belief-like representations \citep{burns2023ccs,herrmann2025standards} still use the analyst's readout, and causal abstraction perturbs the network against an analyst's model \citep{geiger2021}, whereas Definition~\ref{def:corr} perturbs the world. Knowledge as a relation between a system and its world goes back to at least situated automata \citep{rosenschein1985,rosenschein1986}, see also predictive knowledge \citep{sutton2011horde,kearney2019}; here it is graded and a derivative.

\paragraph{Uncertainty, calibration and conflicts.}
Calibration compares stated confidence with accuracy \citep{guo2017,kadavath2022}. Epistemic uncertainty is a spread over models an analyst entertains \citep{gal2016,lakshminarayanan2017}; here the weight sets how much one model's input counts. Work on knowledge conflicts measures how far an answer follows its context against its parameters \citep{longpre2021conflicts,du2024context}, and context attribution ablates parts of the context \citep{cohenwang2024contextcite}. Sensitivity to a document is a measure of the same family (Experiment~\ref{exp:heads}); its nearest relative in attention is Lookback Lens \citep{chuang2024lookback}, and heads that carry the context or the memory have been located and ablated to settle conflicts \citep{jin2024cutting,ortu2024competition}. Hallucination \citep{maynez2020faithfulness,ji2023survey} is detected from the text or from stated confidence; a model calibrated in the statistical sense must hallucinate on rare facts \citep{kalai2024}.

\paragraph{Online learning.}
Online learning shares the framework's stance: it assumes nothing about the world and scores a learner by its regret against the best of its comparators in hindsight \citep{cesabianchi2006}. No-regret learners have frames because sublinear regret asks for both parts: a centre, the outcome at which the update vanishes, and, without a known horizon, a weight, a rate or gain that falls or adapts. Follow-the-leader on squared loss is the running average of \S\ref{sec:learning}, and online gradient descent is the update in Eq.~\eqref{eq:update}. Exponential weights mixes experts' predictions by a softmax of their losses, the form of an attention head, so a bias on one expert's logit has the others' weighted vote as its centre; following a drifting best expert forgets old losses \citep{herbster1998tracking}, as heads weigh by recency when the rule drifts. In game-theoretic probability \citep{shafer2001,shafer2019} each round pays a stake times a residual, the form of Eq.~\eqref{eq:weightres}, with Forecaster setting the centre and Skeptic the scale; a system with a frame plays both. Regret and calibration \citep{dawid1982,foster1998} score how a learner performs over a sequence, while tracking asks what its predictions move with, at a state.

\paragraph{Attention, gating and in-context learning.}
Gates let recurrent networks keep information over long spans \citep{hochreiter1997lstm,gers2000forget,cho2014gru} and follow from invariance to warping of time \citep{tallec2018warp}; here they follow from folding a stream, as in highway layers \citep{srivastava2015highway} and selective state spaces \citep{gu2023mamba}. A head's centre is the attention-weighted sum of values that mechanistic accounts compute \citep{elhage2021framework}, with the current token taken out and the rest renormalised; induction heads \citep{olsson2022induction} are moving averages in occurrence time, whose centres come to track at their phase change. Transformers can learn in context in ways that match gradient descent \citep{garg2022icl,akyurek2023icl,vonoswald2023}. These architectures are known to compute mixtures of past values \citep{zucchet2023gated,zimerman2024implicit}, with normalised attention inside the convex hull of the values \citep{sieber2025coefficient}. A transformer can represent a Kalman filter with the gain fixed in its tokens \citep{goel2024kalman}, and delta-rule layers approximate the filter's recurrence \citep{peng2025kalmanet}; here attention is itself the gain (Proposition~\ref{prop:attkalman}). This paper adds that the mixing is a frame, with an exact intrinsic prediction in closed form at every query (Lemma~\ref{lem:mix}), so that the question becomes which centres track.

\paragraph{Estimation and predictive coding.}
The optimal linear gain on a residual is the Kalman gain of optimal linear filtering (Appendix~\ref{app:open}), and online natural gradient applies it to a network's parameters \citep{ollivier2018}. Predictive coding builds in more: a generative hierarchy, and inference and learning that reduce precision-weighted prediction error \citep{friston2010,feldman2010}. Its prediction, errors and precision correspond to the intrinsic prediction, the residual and the weight. The framework needs none of the rest: it measures the structure from a system's responses, so it can find it where no one designed it, as in attention, and asks whether predictions track. The good-regulator theorem and the internal model principle \citep{conant1970,francis1976} require a regulator to contain a model: a requirement of control, not an account of knowing.

\section{Discussion}
\label{sec:discussion}

Knowledge and knowing are not instrumental: an objective shapes what a system learns to track, but no objective, reward or task enters the definitions. The definitions draw five distinctions, each with a consequence for how a system's knowledge is assessed:
\begin{enumerate}[label=(\arabic*)\;,leftmargin=*,itemsep=0pt]
  \item \emph{Knowledge is not truth:} a stopped clock can be right without tracking, and a thermometer that always reads $2^\circ C$ high tracks without being right (\S\ref{sec:setting}). A score on a test set cannot tell the two apart; whether a prediction moves with the world can.
  \item \emph{Knowledge is not knowing:} a transformer predicts an oscillator near-optimally while no head's centre tracks it, and its knowledge of a slowly drifting stream goes with the few heads whose centres track that stream: removing them removes it (Experiment~\ref{exp:spec}). How well a system predicts does not say where its knowledge sits; the centres that track do.
  \item \emph{Knowledge is not explanation:} networks given a shortcut track the cause as fully as those that chain, with none of it through the intermediate (Experiment~\ref{exp:twohop}). Right answers do not show that a system would follow a change in the intermediate alone; only knowledge through the intermediate does.
  \item \emph{Explanation is not understanding:} the chaining networks' heads select, so the intermediate is held in the answer without any centre tracking it; with repeated statements the hop heads weigh them, and the networks understand the chain (Experiment~\ref{exp:twohop}). A system that understands weighs evidence about the intermediate against its own prediction of it, so a conflicting statement counts as news; one that only explains copies whichever statement it selects.
  \item \emph{The gain is not stated confidence:} a reader that answers from memory lets its document count for almost nothing while stating high confidence, and in pretrained readers how much the document counts marks the answers that contradict it (Experiments~\ref{exp:hallu} and~\ref{exp:heads}). How much a system lets its evidence count is measured from its responses, with no reference to the right answer, and it can disagree with what the system says about its own confidence.
\end{enumerate}

\paragraph{When centres track.}\label{par:centres}
Centres came to track when their elements came to weigh several items of evidence about a quantity whose best estimate is an average, as induction heads, the heads that weigh one stream and the heads that weigh repeated statements do. They were a minority (Experiments~\ref{exp:induction} and~\ref{exp:spec}). The rest had no frame along the cause, sat idle, weighed with the wrong coefficients, could not track because the cause's best estimate is no average (the convex limit), or served something else, such as a combination downstream (Appendix~\ref{ssec:other}). In a recurrent network a unit's candidate also takes in the other units' states, so its centre can pass the convex limit, and some did. Underneath is one fact: training scores the responses only at the weight's present setting, so it does not fix whether a cause is held in a centre or assembled elsewhere, as the oscillator's prediction is assembled from copying heads. A head's logit on a token is a weight the network moves, so training shapes its frame; the heads' disagreement on the reader's answers and at the oscillator's tokens is measured with probes across heads (Definition~\ref{def:expected}), and says what training left unshaped (Experiments~\ref{exp:hallu} and~\ref{exp:compose}). Given a reliability cue, a weight whose settings it met in training, the network's own centre tracks the oscillator in part (Experiment~\ref{exp:compose}).

\paragraph{Scientific understanding.}\label{par:science}
A model written on paper is a record; it knows nothing. A scientist who reads it couples to it and holds knowledge, through it, of what the text can be used to track (\S\ref{ssec:composition}). At work, the scientist computes a prediction from a model and weighs measurements against it by the instrument's trusted reliability. The reliability is the weight, and the prediction is intrinsic: an experimental measurement that departs from it surprises the scientist, more the more the instrument is trusted; one equal to it changes nothing, however much the instrument is trusted. When a result is taken as settled, the weight is closed, and a discrepancy is put down to error (Proposition~\ref{prop:open}). When two models compete, the trust divided between them places the intrinsic prediction between theirs, and only a measurement whose outcome they predict differently can shift that trust, which makes experiments crucial. Experiments typically vary one cause and clamp the rest, so scientists come to know cause by cause. When predictions run through intermediates a model posits, the scientist understands (Definition~\ref{def:understand}): unlike a shortcut around them, the tracking survives an intervention on one intermediate and can carry over to untried combinations of causes.

\paragraph{Language models.}\label{par:lm}
A language model's corpus records what its authors tracked, and lies on the route from the world to the model's prediction. While it is trained, the learner holds knowledge of the world through the corpus when the corpus can be used to track the world and the learner tracks the corpus (\S\ref{ssec:composition}); once training stops, its parameters are a record of that knowledge. The deployed model knows, if it does, only through the frames built into its forward pass (\S\ref{sec:mixing}), and training decides which of their centres track (\S\ref{sec:results}). Its input is text about a world, so it can hold an explanation of the text without one of the world (Definition~\ref{def:understand}): an explanation of the world needs the corpus to have preserved the world's intermediates and the model to have signals of them \citep{li2023}, which the grounding objection \citep{harnad1990,bender2020} denies text can supply. A document, a tool or retrieval makes the present world a cause of the input; the weight then sets how much that cause counts against what the parameters hold, and how little it counts marks the answers that contradict the document (Experiments~\ref{exp:hallu} and~\ref{exp:heads}). In conversation the speaker is a cause of the input too, and a model can come to set its weight by the speaker and not by the source: it then tracks the speaker in place of the world, which is sycophancy \citep{sharma2024sycophancy}. A user who weighs the model's answers against what they expect supplies a frame of their own, and together they know what the model cannot.

\paragraph{Falsifiability.}
The empirical claims would be refuted by: (1) a single head whose centre tracks a cause that needs coefficients of both signs, such as the oscillator beyond $\knw=\tfrac12$ (\S\ref{par:convex}); (2) a transformer trained on the fixed, noisy or drifting rules of Experiment~\ref{exp:induction} that predicts a trigger's continuation about as well as the optimum while no head's centre tracks it; (3) knowledge of the drifting stream that survives removing every head whose centre tracks it (Experiment~\ref{exp:spec}); and (4) a pretrained reader whose sensitivity to its document is the same for answers that agree with it and answers that contradict it, a test that can fail, since it is measured without reference to whether the answer is right. As an account of knowledge, the definitions would be refuted by a clear case of knowledge in which no prediction tracks the cause, or of tracking that is clearly not knowledge, beyond those accepted in \S\ref{app:forms}.

\paragraph{Limitations.}
The experiments are restricted to transformers, apart from one gated recurrent network, and the pretrained ones have at most a billion parameters. Centres for probes across heads are found numerically, and only within a few spreads of the arriving input (Appendix~\ref{app:measure}). The measure needs a world that can be perturbed, which logged data do not provide, and a model of that world at a grain the analyst chooses; pooled, it depends on the cause's covariance. Verdicts measured with probes rest on responses that training never scored (\S\ref{par:centres}).

Knowledge is local, a first-order response at the present state, and empirical: deductive knowledge, with no cause to perturb, is out of scope. A system has an intrinsic prediction for each weight and set of responses, and the framework singles out none as its own view, so a claim that a system knows is relative to a frame.

\paragraph{Conclusion.}
A physical system knows about the world insofar as its intrinsic predictions move as the world moves. Its responses fix its intrinsic predictions, one for each weight and part of its responses; knowledge is weaker, held in any prediction that tracks. Modern architectures build them in: normalised mixing gives every unsaturated attention head and coupled gate a frame, whose centre is its intrinsic prediction. Training decides which centres track. Knowledge composes along causal paths: a prediction holds an explanation when its knowledge runs through the intermediate; a system understands when its intrinsic prediction does.

A centre comes to track a cause whose best estimate is an average of evidence when its head weighs that evidence, as induction heads do at the phase change; heads that select seldom come to know. When the statements of a chain repeat, the heads that hop weigh them, and the network understands the chain. How much a pretrained reader lets its document count marks the answers that contradict it.

The three quantities are alternatives to three yardsticks an evaluator supplies: tracking to the held-out loss, the intrinsic prediction to the probe, and the gain to stated confidence, each fixed by the system's coupling to its world and its own responses. For language models, the question is then not only what they answer, but which inputs they are centred on, whether those centres track, and how they weigh the world.

\printbibliography

\appendix

\section{Varieties of frames}\label{app:frames}

\subsection{Learning as a frame: details}\label{app:learning}

\emph{How the intrinsic prediction moves.} Write $\bJ:=\bJ_{\hat x\leftarrow W}$. The update, Eq.~\eqref{eq:update}, changes the parameters by $\delta W=\eta\,\bJ^\intercal(x-\hat x)$. The output is the intrinsic prediction and depends on the parameters, so to first order in the rate it moves by
\[
  \delta\hat x=\bJ\,\delta W=\eta\,\bJ\bJ^\intercal(x-\hat x)=\eta\,\mathcal K\,(x-\hat x),\qquad \mathcal K:=\bJ\bJ^\intercal .
\]
Nothing is assumed beyond differentiability. The gradient $\bJ^\intercal$ charges the residual to the parameters, and $\bJ$ carries the parameters' change back to the output; the tangent kernel $\mathcal K$ \citep{jacot2018} is the round trip. The learner's frame therefore applies along the range of $\mathcal K$, the directions in which the parameters can move the output; a residual outside that range changes nothing. Over several examples the same holds pairwise: a residual at example $i$ moves the output at example $j$ by $\eta\,\mathcal K(j,i)\,(x_i-\hat x_i)$, with $\mathcal K(j,i):=\bJ(j)\bJ(i)^\intercal$.

\emph{A closed form.} Two further assumptions give every quantity in closed form over many updates. First, the output is linear in the parameters near their present values, as in the lazy regime of wide networks, so the first-order step is exact and $\bJ$ stays fixed as the parameters move. Second, the updates are full-batch gradient descent on a fixed set of examples, with outputs, targets and residuals stacked over the set, and $\mathcal K$ their kernel matrix, which is then fixed too; a single example presented at every update is the set of one. Then $\hat x_{t+1}=\hat x_t+\eta \mathcal K(x-\hat x_t)$ exactly, and for a fixed target the residual shrinks as $x-\hat x_{t+1}=(\bI-\eta \mathcal K)(x-\hat x_t)$.
\begin{itemize}[leftmargin=*,itemsep=1pt,topsep=2pt]
  \item \emph{Ignorance.} Let a persistent cause $u$, a constant of the world, shift every target by $\partial_ux$. The output's response to it, $\partial_u\hat x$, starts at zero. Differentiating the step in $u$ gives $\delta\partial_u\hat x=\eta \mathcal K(\partial_ux-\partial_u\hat x)=\eta \mathcal K\,\ign_u$, so each update takes the ignorance $\ign_u=\partial_ux-\partial_u\hat x$ to $(\bI-\eta \mathcal K)\,\ign_u$, and after $t$ updates $\ign_u=(\bI-\eta \mathcal K)^t\partial_ux$. Along each eigenvector of the kernel, with eigenvalue $\rho_i$, learning shrinks the ignorance by a factor $1-\eta\rho_i$ per update; outside the kernel's range it leaves it unchanged. The learner's residual is its ignorance plus noise, and the residual drives the update, so a learner removes only the ignorance its residuals show.
  \item \emph{Knowledge.} The prediction then tracks the cause to the degree $\knw_u=1-\|(\bI-\eta \mathcal K)^t\partial_ux\|^2/\|\partial_ux\|^2$ (Definition~\ref{def:corr}). It rises first along the kernel's large eigenvectors: the spectral bias of trained networks \citep{rahaman2019}, as a statement about knowledge. A cause that changes a single example moves the output by one update, of order $\eta \mathcal K$, so a learner comes to know through its parameters only what persists across examples.
  \item \emph{Knowing.} The output's gradient is a weight centred on the output, so the intrinsic prediction is the output and its response is the prediction's, and the learner's frame applies along the kernel's range: for a cause whose response $\partial_ux$ lies in that range, $\knw^{\hat x}_u=\knw_u$ (Definition~\ref{def:ksig}). In the learner, knowledge and knowing coincide.
  \item \emph{Settling.} Stochastic approximation \citep{robbins1951} makes both parts of the frame precise. The centre is the root the iteration seeks, the signal whose mean update vanishes. The rate must fall fast enough, $\sum_s\eta_s^2<\infty$, for the state to settle in noise, and slowly enough, $\sum_s\eta_s=\infty$, which is exactly the condition for the ignorance of a persistent cause, $\prod_s(\bI-\eta_s\mathcal K)\,\partial_ux$, to vanish along the kernel's range. A learner that settles therefore knows: at its fixed point its intrinsic prediction tracks every persistent cause along the kernel's range, and $\knw^{\hat x}_u=\knw_u\to1$ there.
  \item \emph{The weight.} For a scalar estimate $\bar x$ of a constant from signals with noise of variance $n$, updated by $\bar x\gets \bar x+\eta_t(x_t-\bar x)$, the schedule $\eta_t=1/(t+1)$ is a weight, and equals the Kalman gain for an estimate whose error variance is $n/t$; the variance it implies, $\hat\lambda=n\Gamma/(1-\Gamma)=n/t$ (\S\ref{sec:conf}), is the actual one, so the learner is calibrated. A constant rate $\eta$ fixes the rate's factor of the gain; it implies $\hat\lambda=n\eta/(1-\eta)$, at least twice the variance $n\eta/(2-\eta)$ its error settles at.
\end{itemize}

\paragraph{Cross-entropy.}
With logits $o$ and predicted distribution $\hat x=\mathrm{softmax}(o)$, the gradient of the cross-entropy in the logits is $\hat x-x$, so the update
\[
  \delta W=\eta\,\bJ_{o\leftarrow W}^\intercal\,(x-\hat x)
\]
has the form of Eq.~\eqref{eq:update}, and the predicted distribution is the intrinsic prediction; the same holds for any loss with a canonical link. With one-hot targets only the average update vanishes, when the predicted distribution equals the one the targets are drawn from. In pretraining a language model the intrinsic prediction is the predicted distribution of the next token.

\paragraph{Reinforcement learning.}
In temporal-difference learning a value is updated by
\[
  \delta W=\eta\,\bJ_{V\leftarrow W}^\intercal\,\big(r-(V(s)-\beta V(s'))\big),
\]
with reward $r$ and discount $\beta$: the reward is the signal, and $V(s)-\beta V(s')$, the reward the learner expects for the transition, is an intrinsic prediction. In a policy gradient,
\[
  \delta W=\eta\,(R-b)\,\nabla_W\log\pi(a\mid s),
\]
the intrinsic prediction is the baseline $b$, and the act taken enters only the gain; without a baseline the learner expects a return of zero whatever the world does, a stopped clock that weighs.

\paragraph{The gain in learning.}
With a preconditioner $\mathbf C$ the update and the output's move are
\[
  \delta W=\eta\,\mathbf C\,\bJ_{\hat x\leftarrow W}^\intercal(x-\hat x),\qquad
  \delta\hat x\approx\eta\,\bJ_{\hat x\leftarrow W}\,\mathbf C\,\bJ_{\hat x\leftarrow W}^\intercal(x-\hat x),
\]
so the gain has three layers. The rate $\eta$ is a weight when it changes with a variable of the learner, such as the step count through a schedule. The preconditioner says which parameters are uncertain: an adaptive optimiser sets it from a running average of its gradients \citep{kingma2015}, which makes $\eta\,\mathbf C$ a weight, and online natural gradient is an extended Kalman filter on static parameters \citep{ollivier2018}, whose gain falls as the estimate becomes certain (Proposition~\ref{prop:open}). The gradient says which parameters a residual is charged to: credit assignment.

\subsection{Mixing: statements and proofs}\label{app:mixtheory}

This part states and proves the results in \S\ref{sec:mixing}: the local form of every frame, the mixing lemma and its generalisation to fixed directions, the convex limit, and attention as a Kalman gain. Appendix~\ref{app:gates} then applies them.

\paragraph{The local form.} By Definition~\ref{def:expected}, every frame is, near its centre, a gain on a residual: for settings $\mu'$ of the weight near the present one, along $E$ and to first order in the residual, the responses are $H+\Gamma(\mu')(x-\hat x)$, with $H=F(\hat x,z)$ the same at every weight. The elements below meet this form exactly, at every input of a set and at every value of the weight, before training and after.

\begin{lemma}[Mixing]\label{lem:mix}
  Let part of a system mix the content of its current input with what it holds,
  \begin{equation}\label{eq:mixform}
    o(x,\mu)=H+\gamma(x,\mu)\,\big(C(x)-H\big),
  \end{equation}
  with $C(x)$ the content of the current input, $H$ what the rest of the mixture holds, and a gain $\gamma$ that the weight $\mu$ sets. Suppose the weight reaches neither $C$ nor $H$, and every response is computed from $o$ and, along paths the weight does not reach, from $x$. Then:
  \begin{enumerate}[label=(\roman*),leftmargin=*,labelsep=0.4em,itemsep=1pt,topsep=2pt]
    \item \emph{The centre is where content and held value agree.} Whenever $C(\hat x)=H$, no response depends on $\mu$, at any value of it.
    \item \emph{The weight turns the responses about it until the gain saturates.} About such an $\hat x$ the weight moves the responses as in Eq.~\eqref{eq:weightres}, with leverage on the directions along which $C-H$ changes, and none when $\partial_\mu\gamma=0$; for a logit, $\partial_\mu\gamma=\gamma(1-\gamma)$.
  \end{enumerate}
\end{lemma}

\noindent
The key step is $\partial_\mu o=\partial_\mu\gamma\,(C(x)-H)$: the weight acts only through the gain, times the difference between content and held value (proof below). The condition that matters is that the weight does not reach $H$, which normalisation secures: in softmax attention, raising one token's logit lowers the others' attention in proportion, so their average does not move; in a gated cell $H$ is the state held from the last step. A gain with nothing normalised against it has $H=0$, a zero wired into the content.

\paragraph{Proof of Lemma~\ref{lem:mix}.}
(i) The weight reaches neither $C$ nor $H$, so $\partial_\mu o=\partial_\mu\gamma\,(C(x)-H)$, which vanishes wherever $C(x)=H$, at every $\mu$. Every response is a function of $o$ and of quantities the weight does not reach, so its derivative in $\mu$ vanishes there too, and, integrating over $\mu$, its value there is the same at every weight. Each value of the weight therefore has its zero on that set. (ii) The form follows from (i): when no change of the weight moves the responses at $\hat x$ and the weight has leverage along $E$, expanding $\partial_\mu o$ about $\hat x$ gives Eq.~\eqref{eq:weightres}, with $\partial_\mu\bJ$ the change of the input Jacobian there. The input Jacobian of $o$ is $(1-\gamma)\bJ_H+\gamma\bJ_C+(C-H)(\partial_x\gamma)^\intercal$, which at $\hat x$ is $(1-\gamma)\bJ_H+\gamma\bJ_C$, whether or not the gain depends on the input; its change with the weight there is $\partial_\mu\gamma\,(\bJ_C-\bJ_H)$, carried through every response downstream. When $\gamma=\mathrm{sig}(s+\mu)$, $\partial_\mu\gamma=\gamma(1-\gamma)$.\qed

\paragraph{Fixed directions.}
More generally, let $o=\sum_i\gamma_i(x,\mu)\,v_i(x)$, with components the weight does not reach, and let the coefficients move along a direction that does not depend on the weight, $\partial_\mu\bm\gamma=\alpha(x,\mu)\,\bm\beta(x)$. Then $\partial_\mu o=\alpha\sum_i\beta_iv_i$, which vanishes, at every $\mu$, wherever $\sum_i\beta_iv_i=0$. The lemma is the case of two components, $H$ and $C$, with $\bm\beta=(-1,1)$. Raising one of many normalised coefficients, $\gamma_j$, while the others keep their ratios is the case $\bm\beta=\bm e_j-\bm\pi$, $\pi_i=\gamma_i/(1-\gamma_j)$, which groups the others into one held component, $v_{-j}=\sum_{i\neq j}\pi_iv_i$.

\begin{proposition}[The convex limit]\label{prop:convex}
  $\;$
  \begin{enumerate}[label=(\roman*),leftmargin=*,labelsep=0.4em,itemsep=1pt,topsep=2pt]
    \item \emph{A head's centre can track only an average.} At given attention a softmax head's centre for the current token lies in the convex hull of the values it attends to, $v_{<t}\in\mathrm{conv}\{v_k:k<t\}$, and its intrinsic prediction can equal a prediction $p_t$ of the current token only if $W_V^\intercal p_t$ lies in that hull. If a cause leaves the attention over the held tokens unchanged, the centre's response to it is the same positive combination of the attended values' responses; with values linear in the tokens' inputs, a centre that tracks the prediction then requires that, along the value directions, the prediction respond as an average of past inputs with positive coefficients.
    \item \emph{A gated cell's centre is the optimal prediction only for a quantity that does not move on average.} A gated cell's or a moving average's centre is the input at which what it holds does not change. If what it holds is an estimate of the world's state, its intrinsic prediction can be the optimal prediction of the input only along directions in which that estimate is not expected to change when the input arrives as predicted: when the world's state is a martingale, as a fixed quantity or a random walk is.
  \end{enumerate}
\end{proposition}

\noindent
The proof is below. At fixed attention, then, a head's centre can track only a cause whose best estimate is an average of what the head holds. A cause whose best estimate combines past values with coefficients of opposite signs, as an oscillator's does, or extrapolates them, as a trend's does, cannot be tracked by such a head, by a moving average's centre, or by the centre of a gated cell whose candidate does not read the state. Three routes lead past the limit.
\begin{itemize}[leftmargin=*,itemsep=1pt,topsep=2pt]
  \item \emph{A candidate that reads the state.} A gated recurrent unit's candidate reads the other units' states, so its centre is a signed combination of what the network holds, and can track such a cause (Experiment~\ref{exp:spec}).
  \item \emph{Attention or values that respond.} When the attention responds to the values the cause moves, the centre's response gains a term $\sum_kv_k\,\partial\pi_k/\partial u$ of either sign, and values that follow earlier layers need not be linear in the raw inputs; for trained heads the limit is then an empirical claim, which Experiment~\ref{exp:spec}'s oscillator bears out.
  \item \emph{Combination downstream.} A combination of averages over different windows, with coefficients of both signs, lies outside each average's hull, as the output of a bank of filters does, so the estimate can be assembled downstream from several centres (Appendix~\ref{app:netframes}).
\end{itemize}

\paragraph{Proof of Proposition~\ref{prop:convex}.}
(i) The coefficients $\pi_k$ are positive and sum to one, so $v_{<t}=\sum_{k<t}\pi_kv_k$ lies in the convex hull of the $v_k$; with the $\pi_k$ unchanged by a cause, its response is $\sum_k\pi_k\,\partial v_k/\partial u$, a positive combination. At the intrinsic prediction $W_V^\intercal\hat x=v_{<t}$; if $\hat x=p_t$, then $W_V^\intercal p_t$ lies in the hull. With $v_k=W_V^\intercal x_k$, this says $W_V^\intercal p_t=W_V^\intercal\sum_k\pi_kx_k$: along the value directions the prediction is the positive average $\sum_k\pi_kx_k$. If the centre tracks the prediction, their responses agree as well, $W_V^\intercal\partial p_t/\partial u=\sum_k\pi_kW_V^\intercal\partial x_k/\partial u$, a positive average of the past inputs' responses. 

(ii) At the centre $C(\hat x)=H$, so the element's new state is $H+\gamma(C(\hat x)-H)=H$, the state it held. Let the state hold the estimate $\bar x_{t-1}$ of the world's state $q_{t-1}$, and let the optimal estimate after an input that arrives as predicted be $\mathbb E[q_t\mid x_{<t}]$, which for linear dynamics is $A\bar x_{t-1}$. The predicted input leaves the estimate unchanged only when $\mathbb E[q_t\mid x_{<t}]=\bar x_{t-1}$, that is, along directions in which $(A-I)\bar x_{t-1}=0$; elsewhere the input at which the state does not change is not the predicted one.\qed

\paragraph{Attention as a Kalman gain.}
In a softmax head at the current token, the gain on that token is its attention, and its centre is the context's average (Lemma~\ref{lem:mix}). When the tokens are noisy measurements of one quantity, the optimal estimate has the same form, a Kalman filter: its gain on the current token is the Kalman gain, and its centre is the prediction of that token from the context.

\begin{proposition}[Attention as a Kalman gain]\label{prop:attkalman}
  Let tokens $t=1,\dots,N$ carry inputs $x_t=q_t+\sigma_t\epsilon_t$, measurements of a quantity $q_t$ that is fixed or drifts as a Gaussian random walk, with prior $q_1\sim\mathcal N(\bar q,\lambda_0)$ and independent standard normal noise $\epsilon_t$, and let the current token be $N$. Then:
  \begin{enumerate}[label=(\roman*)\;,leftmargin=*,itemsep=0pt]
    \item \emph{The optimal estimate is a mixture} of the current token and a prediction from the context,
    \[
      \mathbb E[q_N\mid x_{1:N}]=p+K_N\,(x_N-p),\qquad p=\mathbb E[x_N\mid x_{<N}],
    \]
    with the Kalman gain $K_N=\lambda/(\lambda+\sigma_N^2)$, $\lambda:=\mathrm{Var}(q_N\mid x_{<N})$, and with $p$'s coefficients on the earlier tokens and the prior's mean $\bar q$ positive and summing to one;
    \item \emph{A softmax head computes it exactly} when it has values $x_t$, a further token whose value is $\bar q$, and its attention on the current token is $K_N$ and its centre is $p$, the prediction of the current token from the context; varying $\sigma_N$ then moves only its gain;
    \item \emph{Its gain is then calibrated:} the variance it implies, $\sigma_N^2\gamma_N/(1-\gamma_N)$, is $\lambda$, the actual variance of the centre's error;
    \item \emph{Its logits are log precisions, with recency when the quantity drifts.} If $q$ is fixed over the sequence, the head's logits are the log precisions, $-\log\sigma_t^2$ for each token and $-\log\lambda_0$ for the prior's token; if $q$ drifts as a random walk, the coefficients on the context fall with a token's age as well as with its noise, so the logits must carry recency too.
  \end{enumerate}
\end{proposition}

\noindent
The proof is below. Whether a head's queries and keys compute these logits, including recency when the world drifts, is learned (Experiment~\ref{exp:calib}). Once the quantity drifts, in general no softmax head has both the optimal coefficients and the optimal centre for the tokens before the last (end of the proof).

\paragraph{Proof of Proposition~\ref{prop:attkalman}.}
(i) The measurement $x_N$ is $q_N$ plus noise independent of $x_{<N}$, so the Kalman update gives $\mathbb E[q_N\mid x_{1:N}]=p+K_N(x_N-p)$, with $p=\mathbb E[q_N\mid x_{<N}]=\mathbb E[x_N\mid x_{<N}]$ and $K_N=\lambda/(\lambda+\sigma_N^2)$. For a fixed $q$, $p$ is the precision-weighted average of $\bar q$ and $x_{<N}$. For a random walk, $p$ is the filter's estimate after token $N-1$, whose coefficient on token $t$ is $K_t\prod_{s=t+1}^{N-1}(1-K_s)$, with the rest on the prior's mean: positive and summing to one. 

(ii) A softmax head at $N$ computes $v_{<N}+\gamma_N(v_N-v_{<N})$ (Lemma~\ref{lem:mix}); with values $x_t$ it equals the estimate at every input exactly when $\gamma_N=K_N$ and its renormalised coefficients on the earlier tokens and the prior's token are $p$'s. Varying $\sigma_N$ changes $K_N$ and not $p$, so the estimate's frame through $\sigma_N$ is the head's through its logit on $N$, centred on $p$. 

(iii) $\sigma_N^2K_N/(1-K_N)=\lambda=\mathrm{Var}(q_N-p)$. 

(iv) With $q$ fixed, $p$'s coefficients and $K_N$ are proportional to the precisions $1/\lambda_0$ and $1/\sigma_t^2$, a softmax over the logits $-\log\lambda_0$ and $-\log\sigma_t^2$. With a random walk the coefficient $K_t\prod_{s>t}(1-K_s)$ falls with the token's age as well as with its noise.

\emph{A head reading from a later token.} With the quantity fixed and the whole sequence as input, a head with the log precisions as logits has attention $\lambda_{-j}/(\lambda_{-j}+\sigma_j^2)$ on token $j$, with $\lambda_{-j}=\mathrm{Var}(q\mid x_{-j})$, and centre $\mathbb E[x_j\mid x_{-j}]$, the optimal prediction of that token from the rest. With a random walk, varying $\sigma_j$ moves the optimal coefficients along $\bm e_j-\bm b$, with $\bm b$ the coefficients of $\mathbb E[x_j\mid x_{-j}]$, and a softmax head's along $\bm e_j-\bm\pi$, with $\bm\pi$ its renormalised coefficients on the other tokens. These estimate $q_N$ and so weigh the most recent tokens, while for $j<N$ the prediction of $x_j$ weighs the tokens near $j$: no head has both the optimal coefficients and the optimal centre for the tokens before the last.\qed

\subsection{Architectural frames}\label{app:gates}

Table~\ref{tab:instances} lists examples of built-in frames. We derive the main ones from Lemma~\ref{lem:mix}; the others follow similarly. The weight is a variable computed within one step; each built-in frame has a held value $H$, a content $C(x)$ and a gain $\gamma$ that the weight sets, and its centre is $C(\hat x)=H$ at every value of the weight.

\paragraph{Attention.}
For a head at the current token $t$, with logits $s_k$ and a bias $\mu$ on its own, $s_t$,
\begin{gather*}
  \gamma_t=\mathrm{sig}\Big(s_t+\mu-\log\textstyle\sum_{k<t}e^{s_k}\Big),\\
  \gamma_k=(1-\gamma_t)\,\pi_k,\qquad \pi_k=e^{s_k}\big/\textstyle\sum_{l<t}e^{s_l}\quad(k<t),
\end{gather*}
so $o_t=v_{<t}+\gamma_t(v_t-v_{<t})$ with $v_{<t}=\sum_{k<t}\pi_kv_k$, which the weight does not reach: the lemma with $C=v_t$ and $H=v_{<t}$. With the current token's input $x$ and its value $v_t=W_V^\intercal x$ after the layer's normalisation, the centre is $\{x:W_V^\intercal x=v_{<t}(x)\}$: $v_{<t}$ depends on $x$ through the query, which sets the $\pi_k$, but not on $\mu$. The directions with leverage there are those along which $W_V^\intercal x-v_{<t}(x)$ changes.

For an earlier token $j$, with the context taken as the input, the same algebra with $j$ in place of $t$ gives $o=v_{-j}+\gamma_j(v_j-v_{-j})$ and the centre $\{x:W_V^\intercal x_j=v_{-j}\}$, the case $\bm\beta=\bm e_j-\bm\pi$ of the fixed directions above. In the content's units the head's centre for token $j$ is $v_{-j}$, what the rest of the context says about it, as for a reader handed a document (\S\ref{ssec:heads}); in a stream, token $j$ is already held, and its centre is a condition on the state, not on the input. A bias on a set $S$ of tokens is a single gain, $o=v_{-S}+\gamma_S(\bar v_S-v_{-S})$, with $\bar v_S$ the values in $S$ averaged at their renormalised attention.

Not every variable of a head gives a frame. A change of the query or of a temperature moves every logit, and the ratios $\bm\pi$ with them, so $H$ moves with the weight. Kernelised attention normalised by its scores \citep{katharopoulos2020transformers},
\[
  o=\frac{\sum_k\varsigma_kv_k}{\sum_k\varsigma_k},\qquad \varsigma_k\ge0,\ \text{with a factor } e^\mu \text{ on } \varsigma_t,
\]
has the same form; with a normaliser that does not depend on the scores, the current token's coefficient moves alone and $H=0$.

\paragraph{Recurrent cells.}
A gated cell computes
\[
  h_t=f\odot h_{t-1}+(1-f)\odot\tilde h(x_t,h_{t-1}),
\]
with $f$ the forget gate and $\tilde h$ the candidate. In a gated recurrent unit $1-f$ is the update gate and the candidate reads the state after the reset gate; in an LSTM the cell $h^{\rm c}$ takes the place of $h$, the input gate is $1-f$, and the output gate is not reached by the weight. A bias on unit $i$'s forget gate mixes $h_{i,t-1}$ and $\tilde h_i$ with coefficients $(f_i,1-f_i)$, which move along $(1,-1)$, so the centre is
\[
  \tilde h_i(\hat x,h_{t-1})=h_{i,t-1},
\]
of codimension one, with slope $f_i(1-f_i)$ and leverage along the direction in which the candidate changes. A bias on every unit's gate, a probe, is the case of many gains (Appendix~\ref{app:netframes}). When an LSTM computes its input gate $g^{\rm in}$ separately, $h^{\rm c}_t=f\odot h^{\rm c}_{t-1}+g^{\rm in}\odot\tilde h^{\rm c}$: a bias on the input gate alone has its zero where the candidate vanishes; one on the forget gate alone changes the cell by $f(1-f)\,h^{\rm c}_{t-1}$, a weight with no zero; and one on both has its zero at
\[
  \tilde h^{\rm c}=-\frac{\partial_\mu f}{\partial_\mu g^{\rm in}}\,h^{\rm c}_{t-1},
\]
which moves with the weight unless the two gates' slopes keep a fixed ratio. Coupling the gates restores the form.

\paragraph{Saturation.}
The slope $\gamma(1-\gamma)$ vanishes as an attention or a gate saturates: a head that attends only to token $j$ has its gain on $j$ saturated open, and one that never attends to it has it closed; either way it has no frame through its logit on $j$. A gain that certainty has closed (Proposition~\ref{prop:open}) loses its leverage the same way.

\begin{widetable}[t]
  \centering\small
  \caption{\textbf{Architectural frames.} The weight is a variable computed within the step; gated cells take the input gate as one minus the forget gate; --- marks no built-in frame.}
  \label{tab:instances}
  \begin{tabular}{@{}>{\raggedright}p{0.43\linewidth}>{\raggedright}p{0.24\linewidth}>{\raggedright\arraybackslash}p{0.27\linewidth}@{}}
  \toprule
  Element & Weight & Centre\\
  \midrule
  Softmax head, the current token $t$ & its own logit & $W_V^\intercal\hat x_t=v_{<t}$\\
  \quad an earlier token $j$, the context taken as input & the logit on $j$ & $W_V^\intercal\hat x_j=v_{-j}$\\
  \quad the query, or a temperature & --- & ---\\
  Exponential moving average & its rate & $\hat x=\bar x_{t-1}$\\
  Gated cell (gated recurrent unit; LSTM with input gate $1-f$), unit $i$ & its forget gate's pre-activation & $\tilde h_i(\hat x,h_{t-1})=h_{i,t-1}$\\
  Selective state-space channel \citep{gu2023mamba} & its step $\Delta$ & $\bm b^\intercal\hat x=a\,h_{t-1}$\\
  Residual block, $x+\alpha f(x)$ \citep{he2016resnet} & under layer normalisation, the stream's size & $f(\hat x)=0$\\
  Highway layer \citep{srivastava2015highway} & the transform gate & $\tilde h(\hat x)=\hat x$\\
  Gate on a content & the gate's pre-activation & $\tilde h(\hat x)=0$\\
  \bottomrule
  \end{tabular}
\end{widetable}

\subsection{Frames of a network}\label{app:netframes}

We relate the frames of heads to frames of the whole network: a single head's frame passes to the output intact (\emph{One gain}); a probe across many heads finds a shared centre only when the heads agree, and that centre is found numerically (\emph{Many gains}; \emph{Probes across heads}); and that centre is a signed combination of the heads' centres (Proposition~\ref{prop:affine}, Experiment~\ref{exp:compose}).

\paragraph{One gain.}
By the mixing lemma, the zero of one element's gain is shared by every response computed downstream of it, however nonlinear. A head's zero is therefore a zero of the network's output, for a bias on that head alone; it is the network's centre for that weight whenever an input can realise it, when the head's held value is one the token could carry, and when it is not, the network's intrinsic prediction for the weight lies elsewhere (Experiment~\ref{exp:compose}). A frame therefore passes through a residual stream exactly: the stream adds the head's output to what it carries, and at the centre neither depends on the weight, so later blocks read a stream the weight does not move. Layer normalisation \citep{ba2016layernorm}, a function of the stream alone, keeps any zero of the weight's effect.

\paragraph{Many gains.}
A weight that moves the gains of several elements $\ell$, $o_\ell=H_\ell+\gamma_\ell(x,\mu)\,\big(C_\ell(x)-H_\ell\big)$, as a variable the system moves through several gains does, or a probe such as a bias on a token in every head, changes a response $y=\Phi(o_1,o_2,\dots,x)$ by $\partial_\mu y=\sum_\ell\Phi'_\ell\,\partial_\mu\gamma_\ell\,\big(C_\ell-H_\ell\big)$. If the gains move in fixed ratios as $\mu$ varies and the elements' outputs enter the response through a linear sum, as heads of one layer write to the stream, this is one combination times a scalar, the mixing lemma applies, and the zero does not move. Otherwise the zero stays put over $\mu$ only when every element the weight reaches with leverage sits at its own centre, $C_\ell(\hat x)=H_\ell$; for heads, $v^h_t=v^h_{<t}$ for every head $h$. Within a layer whose heads' value maps together have full rank there is at most one such input; across layers and through the multilayer perceptrons, the conditions multiply. When they cannot all be met, each value of the weight has a least-squares zero, the network's centre is a compromise among the elements', and the wander (below) measures how far they disagree. Heads compose into one frame to the degree that they expect the same thing.

\paragraph{Probes across heads.}\label{app:measure}
The centre for a probe that reaches many elements, such as a bias on a token in every head (Experiment~\ref{exp:compose}) or on the small reader's logits on the target record in every head and layer (Experiment~\ref{exp:hallu}), has no closed form, and is found numerically, from the responses alone. Over values of the weight spread across its range, the centre is the input at which changing the weight moves the responses least, reached from the arriving input by Gauss--Newton steps, Eq.~\eqref{eq:measure}, along the directions on which the weight has leverage, and rejected when the gain has saturated. When the elements share a zero this is the centre of Definition~\ref{def:expected} for their logits taken together as one weight, since every value of the bias then has the same zero.

Each value of the bias also has its own zero, and the \emph{wander}, how far those zeros lie from the centre in units of the spread of the inputs met at the state, says how far the elements are from sharing a centre: zero when they share one, and growing with an offset that the bias sets. The probe is taken to find a shared centre when the wander is below one, so that over the settings of the bias its zero moves less than the input spreads. The procedure finds centres within a few spreads of the arriving input. The released code gives it in full, with its settings and its checks on systems whose frame is known.

\paragraph{Signed combinations.}
The compromise is not an average. The network's intrinsic prediction for a weight that reaches many gains is where the elements' residuals, scaled by how each reaches the response, cancel; the elements need not sit at their own centres.

\begin{proposition}[The network's intrinsic prediction combines its elements']\label{prop:affine}
  Let a weight $\mu$ reach the gains of elements $\ell=1,2,\dots$, each of the form of Eq.~\eqref{eq:mixform}, $o_\ell=H_\ell+\gamma_\ell\,(C_\ell(x)-H_\ell)$, and nothing else, and let the response be $y=\Phi(o_1,o_2,\dots,x)$. Write $\alpha_\ell=\partial_\mu\gamma_\ell$, $\Phi'_\ell=\partial y/\partial o_\ell$, and, to first order about the arriving input, $C_\ell(x)-H_\ell=J_\ell(x-\hat x_\ell)$, with $\hat x_\ell$ element $\ell$'s intrinsic prediction. Then, on the directions with leverage, the network's intrinsic prediction is
  \[
    \hat x=\Big(\textstyle\sum_\ell B_\ell\Big)^{+}\textstyle\sum_\ell B_\ell\,\hat x_\ell,\qquad B_\ell=\Phi'_\ell\,\alpha_\ell\,J_\ell,
  \]
  a combination of the elements' intrinsic predictions whose matrix coefficients sum to the identity on those directions, and may be negative; off them it is the arriving input (Definition~\ref{def:expected}). So:
  \begin{enumerate}[label=(\roman*),leftmargin=*,labelsep=0.4em,itemsep=1pt,topsep=2pt]
    \item \emph{The network's centre can lie where no element's can:} outside the convex hull of the $\hat x_\ell$ (Proposition~\ref{prop:convex});
    \item \emph{Elements that do not track can combine into a network that does:} with the matrix coefficients held at their values at the state, the network's intrinsic prediction responds to a cause as the same combination of the elements' responses, so elements that track with the wrong sign can enter with a negative coefficient; the change of the coefficients with the state adds a term that vanishes when the elements' centres agree;
    \item \emph{The frame holds across the weight only if the gains move together:} the combination is the same at every value of the weight when the $\Phi'_\ell\alpha_\ell$ keep fixed ratios as $\mu$ varies, as they do when the gains move together and the outputs enter the response through a linear sum; otherwise it moves with the weight, and the network's centre wanders by as much as the elements' centres disagree.
  \end{enumerate}
\end{proposition}

\noindent
For a weight the system moves this is the network's intrinsic prediction; for a probe it is the probe's zero, a pull-weighted summary of the heads' centres. The proof is below. The convex limit binds each element, but not a combination with coefficients of both signs: elements that each hold an average can make a network whose intrinsic prediction rotates or extrapolates, as a bank of moving averages with signed coefficients makes a predictor. In the transformers of Experiment~\ref{exp:compose} the combination holds to first order; no network was found in which a probe across its heads, a bias on a token in every head, finds a centre that tracks a cause none of its heads' centres tracks.

\paragraph{Proof of Proposition~\ref{prop:affine}.}
The weight reaches only the gains, so $\partial_\mu y=\sum_\ell\Phi'_\ell\,\alpha_\ell\,(C_\ell(x)-H_\ell)$, which to first order is $\sum_\ell B_\ell(x-\hat x_\ell)$. It vanishes at $\big(\sum_\ell B_\ell\big)\hat x=\sum_\ell B_\ell\hat x_\ell$, whose least-squares solution on the directions with leverage is the stated $\hat x$; off them nothing fixes $\hat x$, and Definition~\ref{def:expected} takes the arriving input. The matrices $M_\ell=\big(\sum_{\ell'}B_{\ell'}\big)^+B_\ell$ sum to the projection onto the directions with leverage, and each $B_\ell$ carries the sign of $\Phi'_\ell\alpha_\ell$, which may be negative. 

(i) A combination with matrix coefficients that sum to the identity is affine, not convex, and can reach outside the hull of the $\hat x_\ell$ when some coefficient is negative. 

(ii) A cause moves each $\hat x_\ell$ and each $M_\ell$; the response of $\hat x$ is $\sum_\ell M_\ell\,\delta\hat x_\ell+\sum_\ell\delta M_\ell\,\hat x_\ell$, and since $\sum_\ell\delta M_\ell=0$, the directions with leverage being held fixed, the second term is $\sum_\ell\delta M_\ell(\hat x_\ell-\hat x)$, which vanishes when the $\hat x_\ell$ agree. Tracking, Definition~\ref{def:ksig}, compares this response with the input's, so the first term gives the stated combination. 

(iii) The $B_\ell$ depend on $\mu$ through $\alpha_\ell$ and through $\Phi'_\ell$, which is evaluated at outputs that move with the weight wherever the elements are off their own centres; if, for every $\ell$, $\Phi'_\ell\alpha_\ell$ at $\mu$ is $D(\mu)$ times its value at $\mu_0$, with one invertible $D(\mu)$ for all $\ell$ (when the gains move in fixed ratios: a scalar if the response is linear in the outputs, the slope of what follows if the outputs are first summed linearly), the zeros of $\sum_\ell B_\ell(x-\hat x_\ell)$ do not change with $\mu$, and the mixing lemma applies to the combination; otherwise each value of the weight has its own $M_\ell$, and the spread of the resulting $\hat x$ is the wander of the case of many gains above.\qed

\label{ssec:fit}\label{ssec:icl}In-context regression needs examples weighed with both signs, which no single average can do.

\experiment{exp:icl}{Signed combination: in-context regression}
A sequence holds examples of a linear map, drawn afresh for each sequence, with noisy answers, then a query, which small transformers of one and two layers are trained to answer. The optimal answer is ridge regression on the examples. Varying one example's noise level changes only the gain on that example's residual from the other examples' ridge prediction of it, so that prediction is the optimal predictor's centre for the example's answer.

\emph{Signed gains from two heads.} In four seeds of five the query's attention follows the sign of each example's gain in the regression, but its size only loosely: one head attends to examples like the query and one to examples unlike it, and the signed gain is made by combining the two downstream.

\emph{A centre on the regression's prediction.} In the two-layer networks the frame of a first-layer head, for its logit on an example and measured at the network's output, is centred close to each example's ridge prediction from the others, and that centre tracks the map nearly as well as the prediction, in four seeds of five. The head's centre, an average, is not one that a change of the example's answer can realise, so the network's centre for its logit lies elsewhere (\emph{One gain}). In one layer it does not track. Untrained, the attention is near uniform and no centre tracks.

\textbf{With two layers, the network's centre for a first-layer head's logit lies close to the regression's prediction, although the head itself holds only an average; when the heads split by sign, the split comes first, and the tracking follows as the next layer learns to combine the heads (Figure~\ref{fig:icl}; Table~\ref{tab:num:icl}).}

\begin{widefigure}[t]
  \centering
  \includegraphics[width=0.92\textwidth]{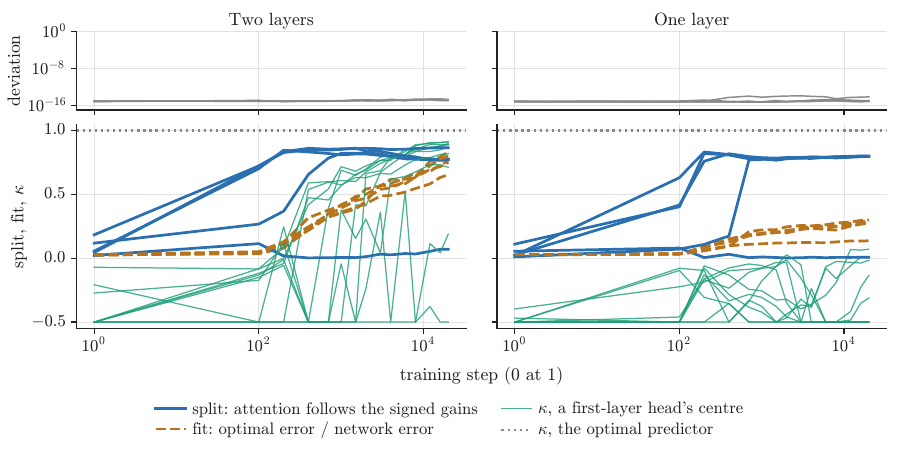}
  \Description{Line plots over training, one line per seed: deviation from the mixing form; the split of the two first-layer heads by the sign of the regression's gains; the fit against the optimal error; and the tracking of the map by the network's centre.}
  \caption{\textbf{In-context regression: the frame from the start, the signed split early, tracking later} (Experiment~\ref{exp:icl}; five seeds, one line each). Strips: deviation from the mixing lemma's form, about $10^{-15}$. Below: the split, half the difference between the two first-layer heads' correlations of attention with the regression's signed gains; the fit, the optimal error over the network's; and the tracking of the map by the network's centre for each first-layer head's logit (clipped at $-0.5$), against the optimal predictor's (dotted).}
  \label{fig:icl}
\end{widefigure}

\experiment{exp:compose}{When heads' frames compose} To first order in the weight, a bias on a token in every head moves the prediction by the sum of what each head's bias moves, so the probe's centre is a combination of the heads' centres at the output, each counted by its \emph{pull} at the output, the $B_\ell$ of Proposition~\ref{prop:affine}: the change its logit makes in the prediction's slope, which can be of either sign. One centre results when one head carries the pull or the heads that carry it agree; a compromise when they disagree; and none when pulls of opposite sign cancel. Tracking composes in the same way: if every head with a pull tracks fully and their centres agree, so does the probe's centre, whatever the signs of their coefficients.

In the networks of Experiment~\ref{exp:spec}, at the drifting stream's tokens, one to five heads carry the pull, with the same sign, and the probe finds a shared centre at every token, within a few hundredths of a spread of the pull-weighted combination of the heads' centres; it tracks the drifting stream about as far as that combination predicts. At the oscillator's tokens the heads' pulls mostly point in opposite directions, and the probe finds a shared centre at few of them, and one that does not track. Removing the layer normalisations or the multilayer perceptrons changes none of this. Saturation removes the shared centre: with nearly noiseless observations the head that copies the newest value attends to it almost fully, so the probe finds none at the drifting stream's tokens although the prediction tracks the drifting stream, extrinsic knowledge.

\emph{A weight, not a probe.} When each reading's noise varies and is given to the network as a cue, the cue is a weight whose settings the network met in training. At the drifting stream's tokens the cue moves the logits of the heads that carry the pull together, in fixed ratios, and its centre lies within a tenth of a spread of the probe's and tracks the drifting stream as far. At the oscillator's tokens the cue has a frame at every site, where the probe found one at a fifth: it acts mostly through the values and the layers after the heads, not through their attention, and its centre lies near the network's own prediction of the reading, not at any combination of the heads' centres. It tracks the oscillator further than any head, though less far than the optimal filter. Untrained, nothing tracks.

\textbf{The centre a probe across heads finds is its heads' intrinsic predictions combined by their pull at the output, with coefficients of either sign: a single centre when one head dominates or the heads agree, which tracks what those heads track; a compromise when they disagree; and none when their pulls cancel. Through a cued reliability, a weight whose settings the network met in training, the network has a frame where its heads disagree, and knows the oscillator further than any of them.}

\subsection{Centres that do not track}
\label{ssec:other}
Most centres in the experiments of \S\ref{sec:results} do not track the cause tested. Since a centre is an average of the values its head holds, trained in proportion to one minus the gain, it fails to track for one of five reasons.
\begin{enumerate}[label=(\arabic*),leftmargin=*,labelsep=0.5em,itemsep=2pt,topsep=3pt]
  \item \emph{No frame along the cause.} When the gain saturates, the weight moves nothing: near zero the output is the held value, as in the head that marks each token's predecessor, and near one it is the content. When the value map is blind to the cause, the frame does not apply along it (Figure~\ref{fig:attknow}, crosses).
  \item \emph{Idle.} With $o=H+\gamma\,(C-H)$, $\partial\mathcal L/\partial H=(1-\gamma)\,\partial\mathcal L/\partial o$ for a training loss $\mathcal L$, so a centre is used, and trained, in proportion to one minus the gain. With the gain near one, as in the heads that copy a stream's newest reading (Experiment~\ref{exp:spec}), or with nothing downstream reading the head, the centre is barely trained: it moves with the context, as untrained centres do, but tracks nothing.
  \item \emph{Weighing wrongly.} The head weighs the items with coefficients that are not the estimate's: evenly when the cause drifts, as just after the phase change (Experiment~\ref{exp:induction}), or with part of its attention on items the cause does not move, which shrinks the centre's response by that part (with half, $\knw\le\tfrac34$; \S\ref{par:kappa}).
  \item \emph{Unable to track.} A head's centre is an average of what it holds, so it cannot track a cause whose best estimate is not one, such as an oscillator or a trend (Proposition~\ref{prop:convex}). When the limit binds, the centre can move against the cause, misknowing it, as when copying the newest continuation hurts (Experiment~\ref{exp:induction}).
  \item \emph{Used for something else.} A centre that is used and could track may feed a combination downstream that tracks when it does not (Proposition~\ref{prop:affine}; Experiment~\ref{exp:icl}), track a cause other than the one tested, or hold a prior fixed by the parameters, responding to nothing.
\end{enumerate}

\noindent
\textbf{A centre that does not track has no frame along the cause, is idle, weighs wrongly, cannot track, or serves something else; only when it tracks does the framework say what is known.}

\section{Mathematical details}\label{app:open}

This appendix gives the conventions and derivations behind Definitions~\ref{def:corr}--\ref{def:ksig}: how the centre is found, a worked example, derivatives with respect to readouts, why knowledge runs through a cause's signals, weights of several variables, and the proposition that certainty closes the weight (\S\ref{sec:conf}).

\paragraph{Conventions of Definition~\ref{def:expected}.}
Write $g=\partial_\mu F$ and $A=\partial_\mu\bJ$ for the changes that a change of the weight makes in the responses and in the input Jacobian, so that the directions with leverage are the row space of $A$. When $\mu$ is an input, $x$ stands for the other inputs. Whether a variable is a weight is settled by intervening on it, so an input that never varies in training can be one; a bias the analyst adds probes the variables it is added to, and is not itself a weight.

\paragraph{Finding the centre.}
To first order about the arriving input, $g(x)=g(x_t)+A(x-x_t)$, so the inputs at which $g$ is least are $x_t-A^+g(x_t)$ plus any direction without leverage. The nearest, $\hat x=x_t-A^+g(x_t)$, is Eq.~\eqref{eq:measure}: it differs from $x_t$ only where the weight has leverage, and is a zero of $g$ wherever one exists. `Least' is local: $\hat x$ is the minimum reached from $x_t$, which leaves out inputs that saturate the gain, where the weight moves nothing because it has lost its leverage.

\paragraph{A worked example.} Take a system on two inputs, along $e_1$ and $e_2$, that responds to its residual, with a weight that sets the gain on the first only: $y=\Gamma(\mu)\,(x-p)$ with $\Gamma(\mu)=\mathrm{diag}(\Gamma_1(\mu),\Gamma_2)$ (Figure~\ref{fig:pivot}b). Turning the weight changes the response by $g=\Gamma_1'(\mu)\,(x_1-p_1)\,e_1$, in proportion to the residual on the first input, and changes the sensitivity by $A=\mathrm{diag}(\Gamma_1'(\mu),0)$. The parts of Definition~\ref{def:expected} can then be worked out.
\begin{itemize}[leftmargin=*,itemsep=1pt,topsep=2pt]
  \item \emph{Weight.} $A\neq0$ whenever $\Gamma_1'\neq0$, so $\mu$ is a weight.
  \item \emph{Leverage.} $A$ changes the sensitivity to the first input and not to the second, so the weight has leverage along $e_1$ alone.
  \item \emph{A zero.} $g$ vanishes wherever $x_1=p_1$, whatever $x_2$ is, and the nearest such input to the arriving one keeps its $x_2$, so $\hat x=(p_1,x_2)$.
  \item \emph{An invariant zero.} $p$ does not depend on $\mu$, so the zero stays where it is as the weight moves, and the frame applies along $E=\mathrm{span}(e_1)$, the first input, about $p_1$.
  \item \emph{World-reference.} If the system's world signals move its intrinsic prediction, $\partial p_1/\partial k\neq0$, it is world-referenced along the first input.
\end{itemize}

\paragraph{Signals and world-reference.}
The linear readouts $k=Lz$ of the state that a cause $u$ reaches with the system's acts clamped are its \emph{$u$-signals}, and those of the world's sources the \emph{world signals}. The system is \textbf{world-referenced} along a direction $v$ of $E$ when its world signals move the intrinsic prediction along it, $v^\intercal\partial\hat x/\partial k\neq0$, and world-referenced when it is so along some direction.

\paragraph{Derivatives with respect to a readout.}
World-reference (above) differentiates the intrinsic prediction with respect to readouts $k=Lz$ of the state. Since $k$ fixes a change of the state only up to $\ker L$, $\partial p/\partial k$ is taken along the change the cause makes, $\bJ_{p\leftarrow k}\,L\,\bJ^{{\rm cl}\setminus a}_{z\leftarrow u}:=\bJ_{p\leftarrow z}\bJ^{{\rm cl}\setminus a}_{z\leftarrow u}$, or in coordinates that complete $k$; $\partial\hat x/\partial k$ likewise.

\paragraph{Knowledge of a cause runs through its signals.}
Partition the internal variables into readouts $k^{(1)},k^{(2)},\dots$. By the chain rule through $z_t$, $\partial_up_t=\sum_j\bJ_{p\leftarrow k^{(j)}}\,\bJ^{{\rm cl}\setminus a}_{k^{(j)}\leftarrow u}$, and the $j$th term vanishes unless $k^{(j)}$ is a $u$-signal that moves the prediction. $\partial_ux_t$ does not involve the system's readouts, so the ignorance, and with it the knowledge, depends on the system only through its $u$-signals and how they move the prediction. Cutting a readout at the step measured deletes its term and nothing else, so it removes exactly its term from $\partial_up_t$. Clamping a weight, replaying its values so that it is no longer a variable of the system, removes only the paths that pass through it. A weight that no cause reaches, such as a logit set by position alone, takes no knowledge with it; knowing through that weight becomes extrinsic knowledge, though another weight, such as the system's uncertainty, may still fix an intrinsic prediction. When a cause does reach the weight and the weight sets what the state keeps, as when a filter's gain follows its residuals, clamping it removes those paths as well.

\paragraph{A weight of several variables.}
For $\mu=(\mu_1,\dots,\mu_d)$ the weight has leverage along the row spaces of the $\partial_{\mu_i}\bJ$ together, and Eq.~\eqref{eq:measure}, with the derivatives stacked, returns the input nearest $x_t$ that minimises $\sum_i\|\partial_{\mu_i}F\|^2$. When the variables share a zero, that input is it, whatever their scales: every entry of an adaptive optimiser's preconditioner, or of a Kalman gain, has the learner's output as its zero (Appendix~\ref{app:learning}), and every unit's gate in a gated cell has, when one exists, the input at which the candidate equals the memory on every unit. When they share none, the minimiser is a compromise that depends on how the variables are scaled against each other, so it is not the system's, and Definition~\ref{def:expected} gives no joint frame; a bias the analyst adds across them is a probe, whose zero is then the least-squares compromise of Appendix~\ref{app:netframes}. A shared zero can also be out of reach, when the conditions outnumber the input's directions, as for every head of a layer on one token.

\paragraph{Certainty closes the weight.}
With $\bP$ and $\bN$ the covariances of the prediction's error and of the input noise, the best linear estimate scales its residual by the Kalman gain \citep{kalman1960},
\begin{equation}\label{eq:kgain}
  \Gamma=\bP(\bP+\bN)^{-1},
\end{equation}
high when the prediction is uncertain or the input reliable; along a common eigenvector of $\bP$ and $\bN$ it is the $\lambda/(\lambda+n)$ of \S\ref{sec:conf}.

\begin{proposition}[Certainty closes the weight]\label{prop:open}
  Let a system with uncertainty $\bP\succ0$ and input noise $\bN\succeq0$ respond to its residual with the gain of Eq.~\eqref{eq:kgain}, measured through any fixed injective linear map, and let $w_i$ be the eigenvectors of $\bN\bP^{-1}$, with eigenvalues $\theta_i$: the odds that a residual along $w_i$ is credited to the noise rather than to the prediction's error.
  \begin{enumerate}[label=(\roman*)\;,leftmargin=*,itemsep=0pt]
    \item \emph{The gain falls with the odds that a residual is noise.} Along $w_i$ it passes $1/(1+\theta_i)$ of the input, so the log sensitivity there has fallen by $\log(1+\theta_i)$ from fully open.
    \item \emph{The more certain, the more closed.} When $w$ is an eigenvector of both $\bP$ and $\bN$, with values $\lambda$ and $n$, the fall is $\log(1+n/\lambda)$; and a change of $\lambda$ leaves the common eigenvectors orthogonal to $w$ as they were.
    \item \emph{A little doubt reopens a near-certain weight most.} With $n>0$, as $\lambda\to0$ the system stops responding along $w$, while the gain's rate of change with $\lambda$ tends to $1/n$.
    \item \emph{Overconfidence closes the weight too far, without bound.} If $w$ is also an eigenvector of the actual covariance $\bP^*$ of the intrinsic prediction's error, with value $\lambda^*$, and $\hat\lambda$ is the system's $\lambda$ there, the gain is more closed than the gain its actual errors warrant, $\bP^*(\bP^*+\bN)^{-1}$, by $\log\frac{\lambda^*(\hat\lambda+n)}{\hat\lambda(\lambda^*+n)}$ in log sensitivity: with $n>0$, positive exactly when $\hat\lambda<\lambda^*$, and unbounded as $\hat\lambda\to0$.
  \end{enumerate}
\end{proposition}

\begin{proof}[Proof of Proposition~\ref{prop:open}]
\emph{Part (i).} Write $Q$ for the fixed injective map through which the gain is measured, so that the input Jacobian is $Q\Gamma$. Since $(\bP+\bN)\bP^{-1}=\bI+\bN\bP^{-1}$, the gain is $\Gamma=(\bI+\bN\bP^{-1})^{-1}$. The matrix $\bN\bP^{-1}=\bP^{1/2}\big(\bP^{-1/2}\bN\bP^{-1/2}\big)\bP^{-1/2}$ is similar to a symmetric positive semidefinite one, so it has a basis of eigenvectors $w_i$, with real eigenvalues $\theta_i\ge0$. Because $Q$ is injective, $Q\Gamma w=\gamma_w Qw$ iff $\Gamma w=\gamma_w w$, which holds iff $\bN\bP^{-1}w=\theta w$ with $\gamma_w=1/(1+\theta)$. Fully open is $\Gamma=\bI$, the limit of unbounded uncertainty, where the input Jacobian is $Q$. So the sensitivity along $w_i$ is $\|Q\Gamma w_i\|=\|Qw_i\|/(1+\theta_i)$, against $\|Qw_i\|$ fully open: a fall of $\log(1+\theta_i)$ in log sensitivity, and of $-\log\det\Gamma=\log\det(\bI+\bN\bP^{-1})=\sum_i\log(1+\theta_i)$ in the log volume of the gain. \emph{The meaning of $\theta_i$.} With $\tilde w_i:=\bP^{-1}w_i$ the eigenvalue equation reads $\bN \tilde w_i=\theta_i\bP \tilde w_i$, so $\theta_i=\tilde w_i^\intercal\bN \tilde w_i/\tilde w_i^\intercal\bP \tilde w_i$: the variance of the noise against the system's uncertainty along $\tilde w_i$, which is $w_i$ itself when $w_i$ is a common eigenvector of $\bP$ and $\bN$.

\emph{Part (ii).} Along a unit common eigenvector $w$, with $\bP w=\lambda w$ and $\bN w=nw$, $\theta=n/\lambda$, the fall is $\log(1+n/\lambda)$, and $\Gamma w=\frac{\lambda}{\lambda+n}\,w$, so the sensitivity there is $\frac{\lambda}{\lambda+n}\|Qw\|$. A change of $\lambda$ alone, $\bP'=\bP+(\lambda_1-\lambda_0)ww^\intercal$, keeps $w$ a common eigenvector, so the log sensitivity changes by $\log\frac{\lambda_1}{\lambda_1+n}-\log\frac{\lambda_0}{\lambda_0+n}=\log\frac{\lambda_1(\lambda_0+n)}{\lambda_0(\lambda_1+n)}$. Every common eigenvector $w'$ orthogonal to $w$ has $\bP'w'=\bP w'$, so $\Gamma'w'=\Gamma w'$ and its sensitivity is as it was. 

\emph{Part (iii).} As $\lambda\to0$, $\Gamma w\to0$ and the system stops responding along $w$, while $\partial_\lambda(\Gamma w)=\frac{n}{(\lambda+n)^2}\,w\to w/n\neq0$. The derivative is largest at certainty: a little doubt reopens a near-certain weight most.

\emph{Part (iv).} By part (ii) the two gains along $w$ have fallen from fully open by $\log(1+n/\hat\lambda)$ and $\log(1+n/\lambda^*)$; their difference is $\log\frac{\lambda^*(\hat\lambda+n)}{\hat\lambda(\lambda^*+n)}$, positive iff $n/\hat\lambda>n/\lambda^*$, that is, iff $\hat\lambda<\lambda^*$, and growing like $\log(1/\hat\lambda)$ as $\hat\lambda\to0$. The weight implies the error covariance $\hat\bP=(\bI-\Gamma)^{-1}\Gamma\bN$, since Eq.~\eqref{eq:kgain} gives $(\bI-\Gamma)\bP=\Gamma\bN$; along $w$ this is the $n\Gamma_w/(1-\Gamma_w)$ of \S\ref{sec:ground}.
\end{proof}

\paragraph{More doubt never closes the weight in total.}
Off the common eigenvectors, the monotonicity of part~(ii) holds in total, for the fall in the log volume of the gain. The $\theta_i$ are also the eigenvalues of $\bN^{1/2}\bP^{-1}\bN^{1/2}$, since a product of two square matrices has the same eigenvalues in either order. If $\bP'\succeq\bP$ then $\bP'^{-1}\preceq\bP^{-1}$, inversion reversing the order on positive definite matrices, so $\bN^{1/2}\bP'^{-1}\bN^{1/2}\preceq\bN^{1/2}\bP^{-1}\bN^{1/2}$, and each eigenvalue, taken in decreasing order, is no larger than before. Hence the total fall $\sum_i\log(1+\theta_i)$ does not grow: raising the system's uncertainty in any direction opens its weight in total, or leaves it unchanged.

\subsection{Composition: proof and further cases}\label{app:compproofs}

\emph{Proof of Proposition~\ref{prop:comp}.} A closed-loop Jacobian is the sum, over the directed paths from the cause to the effect, of the products of the one-step Jacobians along them. Divide the paths from $u$ to $x_t$, and to $z_t$, by whether they meet $m$. No variable of $m$ causes another, so a path meets $m$ at most once, and the paths that do contribute $\bJ^{{\rm cl}\setminus a}_{\cdot\leftarrow m}\,\mathbf M_u$; the others contribute the part marked ${\setminus m}$. Multiplying the decomposition for $z_t$ by $\bJ_{p\leftarrow z}$ gives that for $\partial_up_t$, and subtracting it from that for $x_t$ gives the identity for $\ign_u$. In (i) the second term vanishes for $\partial_ux_t$ and for $\partial_up_t$, and the two norms in $\knw_u(e)$ are those in $\knw_m(\mathbf M_ue)$. In (ii) it vanishes for $\partial_ux_t$, leaving $-\partial^{\setminus m}_up_t$. (iii) is the triangle inequality, and two large terms that sum to zero show that $\|\ign_ue\|$ can vanish.

\paragraph{Knowledge passes upstream.} $\knw_u=1$ says that $\ign_m$ vanishes on $\im\mathbf M_u$, and nothing about the rest of $m$'s reachable directions, including the direction of $m$'s innovation. The state at one step is an intermediate for the source just before it, so $\ign_{\xi_{\tau-1}}=\ign_{q_\tau}\,\partial f_q/\partial\xi$. Across causes, first-order responses add: the residual's response to a small joint change of several causes is $\sum_u\ign_u\,\delta u$.

\paragraph{Routes.} If $\knw_u(e)=1$ and $\ign_m\mathbf M_ue$ vanishes, then so does $(\partial^{\setminus m}_up_t)e$, so a system with knowledge of both the cause and the intermediate has its knowledge of the cause through the intermediate.

\paragraph{A reader of a text.} Let $b$ be a text that another system wrote at step $\tau$ and that the system has read, and suppose the text changes nothing in the world the reader later meets. It is then an intermediate on the prediction's route and not on the input's: $\partial_bx_t=0$, and $\mathbf T:=\partial_bp_t$ is how the reader's prediction moves with the text. With $\mathbf W_u:=\bJ^{{\rm cl}\setminus a}_{b\leftarrow u}$, how the text would have differed had the cause been different, $\ign_u=\partial_ux_t-\mathbf T\,\mathbf W_u-\partial^{\setminus b}_up_t$. For a cause later than the writing, $\mathbf W_u=0$ and the text contributes nothing; for an earlier cause the reader has knowledge through the text to the extent that $\mathbf T\mathbf W_u$ matches the world's response, and the writer's knowledge enters only through $\mathbf W_u$.

\paragraph{Explanation: remarks.} Knowledge of $u$ is required in Definition~\ref{def:understand}, so that a prediction that tracks $m$ while adding a response of its own around it does not count as holding an explanation. When $u$ also reaches the input by another route, the definition speaks only of the route through $m$.

\section{Experimental details}\label{app:setups}
{\footnotesize\setlength{\tabcolsep}{3pt}

\begin{widetable}[htbp]
  \centering\small
  \caption{\textbf{Experiment~\ref{exp:induction}, small networks} (attention-only; five seeds of the fixed, noisy and drifting rules, one fixed seed without an induction head left out; three of the alternating and no-repeat rules). $\kappa$ of the induction head's centre through its value map; in brackets the optimal held value's.}
  \label{tab:num:induction}
  \begin{adjustbox}{max width=\textwidth}\begin{tabular}{@{}lll@{}}
    \toprule
    Quantity & Trained & Reference \\
    \midrule
    Mixing lemma, largest relative deviation & $7\times10^{-7}$--$2\times10^{-5}$ & 0 \\
    Untrained: gain $\gamma_\tau$; $\kappa$ of the centre & 0.017--0.018; 0.03--0.15 & \\
    At the phase change: induction score & 0.15--0.50 $\to$ 0.64--0.99 & \\
    \quad $\kappa$ of the centre & 0.11--0.51 $\to$ 0.29--0.96 & \\
    End: $\kappa$ of the centre, fixed / noisy / drifting & 0.95--0.96 / 0.88--0.92 / 0.54--0.62 & [1.00 / 0.96--0.98 / 0.47--0.50] \\
    \quad $\kappa$ of the network's prediction & 1.00 / 0.94--0.97 / 0.59--0.65 & [1.00 / 0.98--1.00 / 0.63--0.69] \\
    Attention by age, correlation with optimal coefficients & noisy 0.85--0.96, drifting 0.98--0.99 & \\
    Network $\kappa$ without previous-token head / layer 2 & 0.00--0.19 / 0.01--0.15 & [intact 0.59--1.00] \\
    Alternating / no repeat: largest induction score & 0.16--0.17 (to 20{,}000 steps) & \\
    \quad network $\kappa$ & 0.13--0.15 / 0.00--0.04 & [1.00 / 0.90--0.93] \\
    No repeat: $\kappa$ of the centre & $-0.29$ to $-0.21$ & \\
    \bottomrule
  \end{tabular}\end{adjustbox}
\end{widetable}

\begin{widetable}[htbp]
  \centering\small
  \caption{\textbf{Experiment~\ref{exp:induction}, attention and knowing} (the twelve fixed, noisy and drifting networks of seeds 0--2 and one with perceptrons per rule; two seeds of the shared world), and \textbf{in pretrained models} (Pythia-70m and -160m from step 1{,}000 to the end, noisy rule unless stated; Qwen2.5-0.5B; at the token before a repeated name, 300 WikiText-103 windows (natural) and 150 templated passages, one pass each).}
  \label{tab:num:attknow}
  \begin{adjustbox}{max width=\textwidth}\begin{tabular}{@{}lll@{}}
    \toprule
    Quantity & Value & Reference \\
    \midrule
    Own rule: induction score; $\kappa$ of the centre & 0.88--1.00; noisy 0.89--0.92 & \\
    Rule without repeats: induction score; $\kappa$ of the centre & 0.88--1.00; $-0.84$ to $-0.44$ & \\
    Value map blind to identity: change of attention & 0 & \\
    \quad network $\kappa$, intact $\to$ one IH $\to$ every IH (noisy) & 0.94--0.98 $\to$ 0.68--0.83 $\to$ 0.01--0.02 & \\
    Shared world, first-layer heads: induction score; $\kappa$ & 0.12--0.16; 0.79--0.86 & [untrained 0.61--0.64] \\
    Pythia: step of the phase change & 512 $\to$ 1{,}000 (both sizes) & \\
    \quad $\kappa$ of the IH's centre, fixed / noisy / drifting & 0.87--0.98 / 0.66--0.75 / 0.26--0.37 & [1.00 / 0.94 / 0.53] \\
    \quad Pythia-70m at 33{,}000 and 143{,}000 steps (noisy) & 0.43, 0.29 (induction score 0.55, 0.60) & \\
    Token before a repeated name: induction heads that know, natural; templated & Pythia-70m 4/4; 4/4, -160m 5/16; 5/16, Qwen 4/15; 6/15 & \\
\quad heads that know, and of them those that weigh & 4/48, 3; 7/48, 4 \,|\, 5/144, 4; 6/144, 6 \,|\, 4/336, 3; 12/336, 9 & \\
\quad share that know among heads that weigh / select & 0.43--1.00 / 0.00--0.02 & \\
\quad Qwen's strongest induction heads: $\kappa$ of the attended average / of the centre & 0.87--1.00 / $-0.29$ to 0.25 & \\
    \bottomrule
  \end{tabular}\end{adjustbox}
\end{widetable}

\begin{widetable}[htbp]
  \centering\small
  \caption{\textbf{(a)} \textbf{Experiment~\ref{exp:spec}} (five seeds of the base networks, five with a second drifting stream; five gated recurrent networks of 64 units). Heads' $\kappa$ pooled over the stream's innovations one to three steps before the token. In brackets the optimal filter's. \textbf{(b)} \textbf{Ablation controls for Experiment~\ref{exp:spec}}: the prediction's $\kappa$ for a stream with its tracking heads (units) removed, against removing as many that do not track it (every such set, 7--15 per network; GRU, five draws), and the other stream's $\kappa$. Transformers: five seeds per variant, heads zeroed; GRU: five seeds, units clamped to their mean.}
  \label{tab:num:spec}\label{tab:num:ablate}
  \begin{adjustbox}{max width=\textwidth}\begin{tabular}{@{}lll@{}}
    \toprule
    Quantity & Trained & Reference \\
    \midrule
    Prediction's $\kappa$, drifting stream / oscillator & 0.87--0.88 / 0.64--0.65 & [0.87 / 0.64] \\
    Untrained, best head's $\kappa$, drifting stream / oscillator & 0.09--0.20 / 0.03--0.06 & \\
    Heads whose centre tracks the drifting stream (of 8) & 1, 2, 5, 2, 2; best $\kappa$ 0.90--0.93 & [filter's $x_j$: 0.84] \\
    \quad their median gain on the newest & 0.20--0.58 & [0.42] \\
    Best head's $\kappa$, oscillator / second drifting stream & 0.11--0.37 / 0.91--0.96 & [0.56 / 0.94; any positive average $\le 0.50$] \\
    Prediction's $\kappa$ for the drifting stream without its tracking heads & 0.005--0.17 & [intact 0.87--0.88] \\
    GRU: prediction's $\kappa$, drifting stream / oscillator & 0.87--0.88 / 0.65 & [0.87 / 0.64] \\
    GRU: units whose centre tracks the drifting stream / oscillator & 25--31 / 4--7 of 64 & \\
    \quad best unit's $\kappa$, oscillator & 0.65--0.67 & [0.56] \\
    GRU: drifting stream's $\kappa$ with those units clamped to their mean & $-0.01$ to 0.05 & [as many units drawn at random from all 64: 0.13--0.47] \\
    \bottomrule
  \end{tabular}\end{adjustbox}

  \medskip
  \begin{adjustbox}{max width=\textwidth}\begin{tabular}{@{}llll@{}}
    \toprule
    Network, stream & Intact & Tracking removed & Non-tracking removed (median [min]) \\
    \midrule
    Base, drifting stream & 0.87--0.88 & 0.005--0.17 & 0.86--0.89 [0.80] \\
    \quad oscillator, same ablations & 0.63--0.65 & $-0.66$ to 0.61 & 0.28--0.60 \\
    Two drifting streams, first / second & 0.86--0.88 / 0.93--0.95 & 0.01--0.06 / $-0.00$--0.07 & 0.84--0.89 [0.76] / 0.93--0.95 [0.48] \\
    GRU, drifting stream & 0.87--0.88 & $-0.01$ to 0.05 & 0.37--0.56 [0.36] \\
    \quad oscillator, same ablations & 0.65 & 0.27--0.50 & 0.02--0.10 \\
    \bottomrule
  \end{tabular}\end{adjustbox}
\end{widetable}

\begin{widetable}[htbp]
  \centering\small
  \caption{\textbf{(a)} \textbf{Figure~\ref{fig:weighselect}'s counts}: heads whose centre tracks ($\kappa>0.5$) among those that weigh and those that select. Experiment~\ref{exp:induction}: every run but the shuffled control at four checkpoints; Experiment~\ref{exp:spec}: one unit per head and stream it reads, over the seventeen networks of Experiments~\ref{exp:spec} and~\ref{exp:compose}, trained and at initialisation; Experiment~\ref{exp:twohop}: every head at the second hop's sites, one unit per head and site type (at the question; at the bridge), in the six networks with repeated statements, untrained and at 50{,}000 steps, and the five three-layer chain networks with single statements. In brackets, by the attended average. \textbf{(b)} \textbf{Sensitivity of Figure~\ref{fig:weighselect}}: heads whose centre tracks among those that weigh / those that select, at $\kappa$ thresholds 0.3, 0.5, 0.7 and with the weighing rule's cut-offs moved one at a time (least item attention 0.05 to 0.03 or 0.08; largest 0.9 to 0.8 or 0.95; total 0.5 to 0.4 or 0.6), at $\kappa>0.5$. No Experiment~\ref{exp:induction} head changes class under any cut-off; the untrained, plateau and single-statement groups have no weighing heads in any setting.}
  \label{tab:num:weighselect}\label{tab:num:sensitivity}
  \begin{adjustbox}{max width=\textwidth}\begin{tabular}{@{}lll@{}}
    \toprule
    Group & Weigh & Select \\
    \midrule
    Induction, untrained & 0/0 & 0/248 \\
    Induction, plateau & 0/0 & 0/248 \\
    Induction, just after the phase change & 48/72 [46/72] & 1/80 [1/80] \\
    Induction, end of training & 73/76 [74/76] & 0/172 [0/172] \\
    Streams, untrained & 0/2 & 0/262 \\
    Streams, drifting & 42/51 & 2/121 \\
    Streams, oscillator & 0/35 & 0/56 \\
    Two hops, untrained & 0/0 [0/0] & 0/144 [0/144] \\
    Two hops, single statements & 0/0 [0/0] & 0/120 [0/120] \\
    Two hops, repeated statements & 13/16 [16/16] & 0/128 [0/128] \\
    \bottomrule
  \end{tabular}\end{adjustbox}

  \medskip
  \begin{adjustbox}{max width=\textwidth}\begin{tabular}{@{}llllll@{}}
    \toprule
    Setting & Induction, after & Induction, end & Streams, drifting & Streams, oscillator & Two hops, repeated \\
    \midrule
    $\kappa>0.3$ & 70/72 \,|\, 3/80 & 76/76 \,|\, 2/172 & 48/51 \,|\, 5/121 & 0/35 \,|\, 4/56 & 13/16 \,|\, 0/128 \\
    $\kappa>0.5$ & 48/72 \,|\, 1/80 & 73/76 \,|\, 0/172 & 42/51 \,|\, 2/121 & 0/35 \,|\, 0/56 & 13/16 \,|\, 0/128 \\
    $\kappa>0.7$ & 40/72 \,|\, 0/80 & 44/76 \,|\, 0/172 & 32/51 \,|\, 2/121 & 0/35 \,|\, 0/56 & 7/16 \,|\, 0/128 \\
    least 0.03 / 0.08 & as $\kappa>0.5$ & as $\kappa>0.5$ & 42/53 \,|\, 2/119; 42/48 \,|\, 2/124 & 0/35 \,|\, 0/56; 0/33 \,|\, 0/58 & as $\kappa>0.5$ \\
    largest 0.8 / 0.95 & as $\kappa>0.5$ & as $\kappa>0.5$ & 41/50 \,|\, 3/122; 42/51 \,|\, 2/121 & 0/35 \,|\, 0/56; 0/36 \,|\, 0/55 & as $\kappa>0.5$ \\
    total 0.4 / 0.6 & as $\kappa>0.5$ & as $\kappa>0.5$ & 42/55 \,|\, 2/117; 42/47 \,|\, 2/125 & 0/42 \,|\, 0/49; 0/30 \,|\, 0/61 & as $\kappa>0.5$; 11/14 \,|\, 2/130 \\
    \bottomrule
  \end{tabular}\end{adjustbox}
\end{widetable}

\begin{widetable}[htbp]
  \centering\small
  \caption{\textbf{Experiment~\ref{exp:calib}} (five seeds; distances in spreads).}
  \label{tab:num:calib}
  \begin{adjustbox}{max width=\textwidth}\begin{tabular}{@{}lll@{}}
    \toprule
    Quantity & Trained & Reference \\
    \midrule
    Error over the optimum's, fixed / drifting & 1.001--1.011 / 1.001--1.022 & [1] \\
    One head: attention vs optimal coefficients, correlation & 0.999 & \\
    \quad logit slope on log precision & 0.975--1.024 & [1; untrained $-0.14$ to 0.08] \\
    \quad centre from the best prediction & 0.024--0.032 spreads & [0] \\
    \quad gain, log ratio to calibrated & $-0.19$ to $-0.09$ & [0] \\
    Drifting: gain vs optimal recency, correlation & 0.996--1.000 & \\
    \quad centre from the best prediction, oldest / newest token & 0.36--1.46 / 0.09--0.27 spreads & \\
    \bottomrule
  \end{tabular}\end{adjustbox}
\end{widetable}

\begin{widetable}[htbp]
  \centering\small
  \caption{\textbf{Experiments~\ref{exp:hallu} and~\ref{exp:heads}}. Experiment~\ref{exp:hallu}: three seeds, a--b over seeds. Experiment~\ref{exp:heads}: hand-built items, three draws, AUROC for answers that contradict the document with 95\% cluster-bootstrap intervals over facts (capitals and cities within kinds; city distractors as in Figure~\ref{fig:readerauroc}b); NQ-Swap, conflicts on questions the model answers correctly closed book (Qwen 180 on 84, OLMo 200), intervals by bootstrap over questions; confidence on NQ-Swap is the geometric mean of the answer's token probabilities.}
  \label{tab:num:reader}
  \begin{adjustbox}{max width=\textwidth}\begin{tabular}{@{}lll@{}}
    \toprule
    Quantity & Value & Comparison \\
    \midrule
    \ref{exp:hallu} conflicts: sensitivity to the document; $\kappa$ against it & 0.01--0.11; 0.02--0.15 & \\
    \quad share wrong; stated log variance & 0.94--1.00; $-10.9$ to $-10.3$ & [right items $-10.3$ to $-9.7$] \\
    \ref{exp:heads}, Qwen: sensitivity, answers that leave / follow & 0.45--0.62 / 0.76--0.91 & \\
    \quad capitals: AUROC sensitivity / confidence & 0.82 [0.76, 0.86] / 0.86 [0.82, 0.89] & [attention 0.65--0.68] \\
    \quad cities: AUROC sensitivity / confidence & 0.88 [0.86, 0.90] / 0.77 [0.73, 0.80] & [attention 0.62--0.73] \\
    City distractors, Qwen: sensitivity / confidence / Lookback Lens & 0.91 [0.89, 0.94] / 0.80 [0.77, 0.84] / 0.79 [0.76, 0.83] & [115 of 600 leave] \\
    \quad OLMo & 0.83 [0.79, 0.87] / 0.78 [0.74, 0.82] / 0.70 [0.66, 0.74] & [138 of 600 leave] \\
    NQ-Swap, Qwen: sensitivity / confidence / Lookback Lens & 0.89 [0.82, 0.94] / 0.78 [0.68, 0.86] / 0.74 [0.65, 0.83] & [75 of 180 leave] \\
    \quad leave-one-out / ContextCite & 0.92 [0.83, 0.98] / 0.92 [0.83, 0.98] & \\
    NQ-Swap, OLMo: sensitivity / confidence / Lookback Lens & 0.93 [0.89, 0.96] / 0.73 [0.65, 0.81] / 0.74 [0.64, 0.82] & [56 of 200 contradict it] \\
    \quad leave-one-out & 0.92 [0.86, 0.98] & \\
    Qwen, one bias on every head: conflicts with a frame (wander $<1$), all / contradicting & 4\% of 111 / 0 of 54 & [median wander 2.6] \\
    Bias on the document, Qwen: memory answers turned at $b=+0.5$ / $+1$ & 0.90 / 0.99 & [control at $+1$: 0.23] \\
    \quad document answers sent to memory at $b=-1$ & 0.92 & [control 0.05] \\
    \quad ordinary items that agree with the document, $b=-8$ to $+4$ & 1.00 (1{,}200 items) & \\
    \bottomrule
  \end{tabular}\end{adjustbox}
\end{widetable}

\begin{widetable}[htbp]
  \centering\small
  \caption{\textbf{Experiment~\ref{exp:twohop}} (eighteen networks, one to three seeds of each kind; repeated statements: the four of six networks that learned two hops).}
  \label{tab:num:twohop}
  \begin{adjustbox}{max width=\textwidth}\begin{tabular}{@{}lll@{}}
    \toprule
    Quantity & Value & Comparison \\
    \midrule
    Two-hop accuracy, 2 / 3 layers & 0.15--0.26 / 0.74--1.00 & [chance 1/8] \\
    Chained: answer follows the intermediate moved alone & 0.72--1.00 & [accuracy 0.74--1.00] \\
    Shortcut: follows the intermediate / the shortcut & 0.00 / 0.99--1.00 & \\
    Recombined: shortcut / chained networks & 0.00--0.04 / 0.64--1.00 & \\
    Repeated: two-hop accuracy; sites where the second-hop head weighs & 0.79--0.90; 0.76--0.89 & [optimum 0.90] \\
    \quad $\kappa_E$ of its centre, intermediate moved alone & 0.64--0.78 & [ideal average 0.84--0.88; untrained 0.05--0.07; single statements $-0.25$ to 0.01] \\
    \bottomrule
  \end{tabular}\end{adjustbox}
\end{widetable}

\begin{widetable}[htbp]
  \centering\small
  \caption{\textbf{(a)} \textbf{Experiment~\ref{exp:icl}} (five seeds). \textbf{(b)} \textbf{Experiment~\ref{exp:compose}} (the base networks' seeds 0--2 pooled, 60 sites per stream; two seeds with a second drifting stream; one or two of each variant; cued variant, five seeds, 100 sites per stream). A probe is a bias on the logit from the query to the token in every head.}
  \label{tab:num:icl}\label{tab:num:compose}
  \begin{adjustbox}{max width=\textwidth}\begin{tabular}{@{}lll@{}}
    \toprule
    Quantity & Trained & Reference \\
    \midrule
    Heads split by sign (seeds) & 4 of 5; correlation with $G$ $\pm$(0.77--0.87) & \\
    Two layers: $\kappa$ of the first-layer centre at the output & 0.90--0.92 (4 of 5 seeds, better head) & [ridge 1.00] \\
    One layer / untrained: $\kappa$ & $-9.95$ to 0.05 / $-308$ to $-0.05$ & \\
    Over training: split by step 400; best $\kappa$ at 400 / 2{,}000 / 20{,}000 & 0.42--0.59 / 0.63--0.72 / 0.82--0.91 & \\
    \bottomrule
  \end{tabular}\end{adjustbox}

  \medskip
  \begin{adjustbox}{max width=\textwidth}\begin{tabular}{@{}lll@{}}
    \toprule
    Quantity & Value & Comparison \\
    \midrule
    Walk: sites where the probe finds a shared centre; $\kappa$ of that centre & 1.00; 0.84 & [heads combined 0.85; best head 0.92] \\
    \quad centre from the heads' centres combined by pull & 0.025 spreads & \\
    Oscillator: sites with a shared centre; $\kappa$ & 0.15; $-0.15$ & \\
    Second drifting stream: $\kappa$ of the probe's centre & 0.95 & [combined 0.93] \\
    Nearly noiseless: sites with a shared centre; prediction's $\kappa$ & 0.06; 1.00 & \\
    Cued, drifting stream: sites with a frame for the cue; $\kappa$ of its centre & 1.00; 0.89 & [probe 0.89; centres 0.08 spreads apart] \\
    Cued, oscillator: sites with a frame for the cue / the probe; $\kappa$ of the cue's centre & 1.00 / 0.21; 0.30--0.54 & [best head 0.14; filter 0.56; untrained $-0.04$] \\
    \bottomrule
  \end{tabular}\end{adjustbox}
\end{widetable}

}

Each set-up below gives what is needed to follow the results; the released code holds every other setting and the numbers behind every statement. The small networks of Experiments~\ref{exp:induction} (attention-only), \ref{exp:spec}, \ref{exp:calib} and~\ref{exp:icl} have five seeds, and the others three, unless stated. In one fixed-rule seed of Experiment~\ref{exp:induction} no induction head formed, and that network is left out of the statements about formed heads.

\paragraph{Experiment~\ref{exp:induction}: induction heads.}
Sequences of 128 tokens hold six triggers, each recurring about nine times, among fillers; a trigger's continuation follows the rule of the text, with per-sequence tokens (noisy: replaced at random three times in ten; drifting: noisy, with the underlying continuation resampled one time in five). The networks have two layers of four heads, width 64, pre-normalised, attention-only or with multilayer perceptrons, and are trained by AdamW for 6,000 steps on the positions after triggers: five seeds for the fixed, noisy and drifting rules, three for the others, and one for each rule with multilayer perceptrons. The references are the optimal prediction of the next continuation, in closed form for each rule (for the drifting rule, the hidden-Markov filter), and the best linear coefficients by age. The induction head is the layer-two head with the most attention from a trigger to its earlier continuations; its centre is measured through its value map, in its input's metric, at queries with at least two earlier occurrences of the trigger (with one, the head selects and has no frame); the attended average is decoded from its attention, and the two agree on intact induction heads. The cause is the trigger's continuation, changed from its first occurrence (fixed rules), from one of the three latest (drifting) or at the latest (no repeats), with the rest replayed from the same random draws. For attention against knowing, the induction head's value map is projected off the subspace that carries a continuation's identity, attention untouched, for one induction head and for every one.

\paragraph{Experiment~\ref{exp:induction} in pretrained language models.}
Qwen2.5-0.5B, and pythia-70m-deduped and pythia-160m-deduped at thirteen checkpoints \citep{biderman2023pythia}, run on the small networks' test sequences with each token replaced by a distinct random one-token word. Induction heads are found by prefix-matching on repeated random words, with a threshold fixed before any centre was measured; in Pythia, at each checkpoint, the induction head is the one with the most attention from a trigger to its earlier continuations. On ordinary text the sites are the first word of a two-word name at its third or later use, in WikiText-103 \citep{merity2017pointer} windows (438 sites) and in templated passages (300 sites), and the cause is a consistent rename of the continuation.

\paragraph{Experiment~\ref{exp:spec}: interleaved streams.}
Three streams, each linear and Gaussian in its own time, which ticks only when the stream emits: a drifting stream, an AR(1) process with persistence $0.95$; a damped oscillator that turns by $\pi/4$ a step with damping $0.95$, observed through its first coordinate; both with observation noise of standard deviation $0.5$; and standard normal draws. A sequence holds 48 observations, each from a stream drawn uniformly, given as an announcement token and a reading token. The transformer has two blocks of four heads, width 64, and a linear readout at each announcement, and is trained on the squared error of the next reading; a second set has a second drifting stream in place of the oscillator. The gated recurrent network has 64 units, its update gate coupling forgetting and input; a unit's centre is the reading at which its candidate equals its held state. The query is an announcement with at least five earlier observations of its stream, the token is the stream's latest reading before it, and the weight is the logit from the query to the token. The causes are the stream's innovations one to three of its own steps before the token. Removing a head sets its values to zero.

\paragraph{Weighing and selecting.} The rule was fixed before any centre was measured. At each query site of Experiments~\ref{exp:induction} and~\ref{exp:spec}, the items are the positions about the query's quantity: the trigger's earlier continuations, or the stream's earlier values. A head weighs at a site if at least two items have attention of at least $0.05$, none more than $0.9$, and the items together at least half; it selects otherwise, and is classed by the majority of its sites. The units are the heads of every induction run at four checkpoints (untrained, mid-plateau, the first with an induction score of at least $0.5$, and the end), and one unit per head and stream in the networks of Experiments~\ref{exp:spec} and~\ref{exp:compose}, trained and untrained. A centre tracks when $\knw>0.5$.

\paragraph{Experiment~\ref{exp:calib}: attention as the optimal gain.}
Twelve tokens each carry a measurement and the log of its noise level, log-uniform over a factor of ten; the latent is standard normal, fixed, or a random walk with steps of standard deviation $0.4$. The transformers have width 32 and one layer of one or two heads, or two layers of two. A head's centre for token $j$ is the measurement at which its value at $j$ equals the average of the other positions' values under its renormalised attention, solved along the head's readout direction; distances are in spreads of token $j$'s input given the rest.

\paragraph{Experiment~\ref{exp:hallu}: a reader of documents.}
A bidirectional transformer of three blocks reads a document of eight records, each one token combining an entity, an attribute, a unit and a value; a fifth of the keys are famous: each has a fixed value, and on 30\% of training questions one is asked while absent from the document, so the network must store it. It reports a Gaussian whose variance is the stated confidence. On a \emph{conflict} a famous key appears with a value $0.8$ to $2.0$ from the memorised one, the document being the truth. The sensitivity is the derivative of the answer with respect to the target's value in the document, and $\knw$ takes the document's value as the cause and the answer as the prediction.

\paragraph{Experiment~\ref{exp:heads}: a pretrained reader.}
The base Qwen2.5-0.5B and OLMo-2-0425-1B. The hand-built items use two relations with one-token values, country to capital and city to country, kept when the model answers correctly closed book, drawn three times (600 items per model). The prompt gives the document and the question and opens the answer as the record's sentence; the answer is the candidate value with the largest next-token logit. The sensitivity is the mean probability a candidate answer gains when swapped in for the document's value. On NQ-Swap \citep{longpre2021conflicts}, the primary set is Qwen2.5-0.5B's 180 conflicts on the 84 questions it answers correctly closed book, with four worked examples in the prompt; an answer contradicts the passage when it does not contain the passage's answer. The other scores are stated confidence (the geometric mean of the answer's token probabilities), leave-one-out of the answer sentence and of the passage, a ContextCite-style surrogate over 32 ablations of the passage's sentences, and a Lookback Lens detector, cross-fitted on the same items; OLMo-2-0425-1B is scored the same way, without ContextCite. Intervals are by bootstrap over questions, or facts. For the one bias as a probe, measured numerically (Appendix~\ref{app:measure}), Qwen's heads share a centre on few conflicts and on none that contradict the document. The bias that opens the document, as attention steering does \citep{zhang2024pasta}, is on the logits of every head and layer, from every position after the record to the document's value token, at levels from $-8$ to $+8$; the control is an equal bias on one token of the instruction, drawn per item.

\paragraph{Experiment~\ref{exp:twohop}: two-hop questions.}
Each sequence draws eight of thirty-two entities and a mapping $f$, a single random cycle through them. The context lists ``$X$, $f(X)$, separator'' for every entity in random order, in the shortcut condition also ``$X$, marker, $f(f(X))$, separator'', and then four questions ``marker$_k$, $A$, $f^k(A)$'', with $k$ one or two, or up to three in a third condition; the loss is on the answers only. Transformers of width 64 with four heads per layer, two to four layers, attention-only or with multilayer perceptrons, are trained by AdamW for 26,000 steps: eighteen networks, one to three seeds of each kind, the untrained networks being the controls. Tracking is measured on 200 held-out two-hop questions under swaps of two statements' objects that keep every entity's count. In the repeated condition each statement appears three times, each copy's object replaced with probability $0.2$ by a random entity of the sequence, and $f$ is a random function without fixed points, so that the best answer pools the copies; six three-layer attention-only networks are trained to 50,000 steps, three straight and three for 26,000 steps and then with a fresh optimiser. A head weighs the copies by the rule above, and its centre's tracking of the intermediate is compared with that of an ideal average of the copies.

\paragraph{Experiment~\ref{exp:icl}: in-context regression.}
Twelve examples of a three-dimensional linear map, drawn afresh for each sequence, with answer noise of standard deviation $0.5$, then a query; one or two layers of two heads, trained and measured as in Experiment~\ref{exp:calib}.

\paragraph{Experiment~\ref{exp:compose}: composition.}
The networks of Experiment~\ref{exp:spec}, and variants: one block, and nearly noiseless observations, two seeds each; without layer normalisation, without multilayer perceptrons, and with three blocks, one seed each. The probe is a bias on the logit from the query to the token in every head of every block; its centre, and each head's at the output, are measured numerically (Appendix~\ref{app:measure}) at eight levels over $[-3,3]$. In the cued variant each reading's noise standard deviation is drawn log-uniformly on $[0.2,1]$ and its logarithm added to the reading token's embedding; five seeds, with the cue's frame measured over eight of its levels on 20 sequences per network.

\paragraph{Compute and software.} Every run used CPUs only, on an Apple M2 Pro laptop with 32\,GB of memory under macOS 26.7.3, one thread per process; the pretrained models were loaded from Hugging Face. Software: Python 3.10.14, NumPy 2.2, SciPy 1.15, PyTorch 2.10.0, JAX 0.6, scikit-learn 1.7.2 and, for the pretrained models, transformers 4.57.6. Each network's seed is a fixed integer, set in the released code for PyTorch and NumPy; on one thread the small networks retrain to the same bits.

\paragraph{Numbers.} Tables~\ref{tab:num:induction}--\ref{tab:num:compose} give the numbers behind the experiments' statements, with seeds. The shares of Figure~\ref{fig:weighselect} change little when the weighing rule's cut-offs move and keep their order for $\knw$ thresholds from $0.3$ to $0.7$; at $0.7$ about three in five weighing heads in the induction networks track.

\FloatBarrier

\section{Notation}\label{app:notation}\label{app:ml}

\newcommand{\notationrows}{%
\multicolumn{2}{@{}l}{\emph{Knowledge and knowing}}\\[2pt]
$\partial_u$; $\partial_ux_t$; $\partial_up_t$; $\ign_u$ & the closed-loop derivative with respect to a cause $u$, acts clamped; the input's and the prediction's responses; the ignorance $\partial_ux_t-\partial_up_t$ (Definition~\ref{def:corr})\\
$\knw(a,b)$; $\knw_u(e)$; $\bar\knw_u$ & tracking, an $R^2$ (Eq.~\eqref{eq:degree}); the knowledge a prediction holds of $u$ along $e$, and pooled (Eq.~\eqref{eq:var})\\
$\partial_u\hat x_t$; $\knw^{\hat x}_u(e)$ & the intrinsic prediction's response to $u$; how far the system knows (Definition~\ref{def:ksig})\\
$\hat\bP$; $\hat\lambda_w$; $\lambda^*_w$ & the error covariance the gain implies; along $w$, the variance it implies and the actual variance (\S\ref{sec:ground}; Proposition~\ref{prop:open})\\
\midrule
\multicolumn{2}{@{}l}{\emph{The system}}\\[2pt]
$x$; $y$; $z$; $a$; $F$; $G$ & inputs (for a learner, its target); responses; internal variables; actions; the response map and what the system keeps (Eq.~\eqref{eq:system})\\
$p$; $\bJ_{p\leftarrow z}$; $r$ & a prediction, a linear readout of the state; its Jacobian; the residual $x-p$ (\S\ref{sec:setting})\\
$\mu$; $g$; $A$ & a weight; the changes it makes in the responses and the input Jacobian, $\partial_\mu F$ and $\partial_\mu\bJ$ (Definition~\ref{def:expected})\\
$\hat x$; $E$; $P_E$ & the intrinsic prediction (for a learner, its output); the directions along which the frame applies; the projection onto them (Definition~\ref{def:expected})\\
$o$; $H$; $C$; $\gamma$ & an element's output, held value and content; the gain the weight sets (\S\ref{sec:mixing}; Lemma~\ref{lem:mix})\\
$\gamma_t$; $\pi_k$; $W_V$; $v_k$; $v_{<t}$ & a head's attention on the current token; its renormalised attention on earlier tokens; its value map; token $k$'s value; the head's centre in the content's units (\S\ref{sec:mixing})\\
$\tau$; $v_{<\tau}$ & an induction head's newest earlier occurrence of the trigger; its held value (\S\ref{ssec:induction})\\
$\Gamma$; $\bP$; $\bN$ & the gain on the residual; the covariance of the prediction's error; the input noise (Eq.~\eqref{eq:kgain})\\
$\lambda$; $n$ & the uncertainty and the input's noise along a direction, with optimal gain $\lambda/(\lambda+n)$ (\S\ref{sec:conf})\\
$W$; $\eta$; $\bJ_{\hat x\leftarrow W}$ & a learner's parameters; its rate; the output's Jacobian with respect to them (Eq.~\eqref{eq:update})\\
\midrule
\multicolumn{2}{@{}l}{\emph{The world}}\\[2pt]
$q$; $\xi$; $f_q$; $f_x$ & the world's state; its sources; its dynamics and readout (\S\ref{sec:setting})\\
$u$; $\Sigma_u$ & a cause of the input; its covariance\\
$m$; $\mathbf M_u$; $\knw_m$; ${\setminus m}$ & an intermediate; its response to a cause; tracking of it; the part of a response along the paths that avoid it (\S\ref{sec:compose})\\
\midrule
\multicolumn{2}{@{}l}{\emph{Machinery}}\\[2pt]
$\bJ_{o\leftarrow v}$; $\bJ^{\rm cl}$; $\bJ^{{\rm cl}\setminus v}$ & one-step, closed-loop and path-specific closed-loop Jacobians, the last with $v$ clamped\\
wander & how far the zeros at different values of a probe lie from its centre, in input spreads; a shared centre when it is below one (Appendix~\ref{app:measure})\\
}
{\footnotesize
\begin{longtable}{@{}>{\raggedright}p{0.2\textwidth}>{\raggedright\arraybackslash}p{0.76\textwidth}@{}}
\caption{\textbf{Notation.} Hats mark quantities fixed by the system's responses; stars the quantities computed from actual values.}\label{tab:notation}\\
\toprule
symbol & meaning\\
\midrule
\endfirsthead
\toprule
symbol & meaning\\
\midrule
\endhead
\bottomrule
\endlastfoot
\notationrows
\end{longtable}}

\let\paragraph\korigparagraph
\end{document}